\documentclass[11pt,a4paper]{article}

\usepackage[margin=2.4cm]{geometry}
\usepackage[T1]{fontenc}
\usepackage[utf8]{inputenc}
\usepackage{lmodern}
\usepackage{microtype}
\usepackage{amsmath,amssymb}
\usepackage{booktabs}
\usepackage{multirow}
\usepackage{array}
\usepackage{graphicx}
\usepackage{xcolor}
\usepackage{enumitem}
\usepackage{placeins}
\usepackage[hidelinks]{hyperref}

\definecolor{accent}{HTML}{0B4F6C}
\definecolor{muted}{HTML}{475569}

\hypersetup{
  colorlinks=true,
  linkcolor=accent,
  citecolor=accent,
  urlcolor=accent,
  pdftitle={Consensus-Gated Lateral Prompting for Mathematical Discovery},
  pdfauthor={Matteo Fischetti}
}

\newcounter{algorithm}
\renewcommand{\thealgorithm}{\arabic{algorithm}}

\newcommand{\ValNTotal}{280}

\newcommand{\ValNFactorial}{140}
\newcommand{\ValPoolPassAcc}{28.9\%}

\newcommand{\ValPoolMajAcc}{37.9\%}

\newcommand{\ValPoolAmsAcc}{39.6\%}

\newcommand{\ValPoolCGDirAcc}{46.8\%}
\newcommand{\ValPoolCGDirK}{131}
\newcommand{\ValPoolCGLatAcc}{45.4\%}
\newcommand{\ValPoolCGLatK}{127}

\newcommand{\ValPoolCGLatVsCGDirP}{0.6271}
\newcommand{\ValPoolCGLatWallSaveAms}{30.7\%}
\newcommand{\ValPoolCGDirWallSaveAms}{26.4\%}

\newcommand{\ValPoolCGLatOutVsAmsAbs}{44.0\%}
\newcommand{\ValPoolCGDirOutVsAmsAbs}{50.2\%}
\newcommand{\ValPoolCGLatTokSaveMaj}{11.1\%}
\newcommand{\ValPoolCGDirTokSaveMaj}{7.3\%}

\newcommand{\ValOverCGDir}{42}
\newcommand{\ValOverCGLat}{35}
\newcommand{\ValOverAms}{6}
\newcommand{\ValOverMaj}{4}
\newcommand{\ValMaxTokObserved}{431{,}852}

\newcommand{\ValClustCGDirVsAmsPP}{+7.2}

\newcommand{\ValClustCGDirVsAmsPHolm}{0.0108}
\newcommand{\ValClustCGDirVsMajPP}{+9.0}

\newcommand{\ValClustCGDirVsMajPHolm}{0.0008}

\newcommand{\ValClustCGLatVsAmsP}{0.0261}
\newcommand{\ValClustCGLatVsAmsPHolm}{0.0521}

\newcommand{\ValClustCGLatVsMajPHolm}{0.0042}
\newcommand{\ValClustMathCGDirK}{100}

\newcommand{\ValClustMathAmsK}{81}
\newcommand{\ValClustMathMajK}{82}
\newcommand{\ValClustMathCGDirAcc}{45.9\%}

\newcommand{\ValClustMathAmsAcc}{37.2\%}
\newcommand{\ValClustMathMajAcc}{37.6\%}
\newcommand{\ValClustMathCGDirVsAmsPHolm}{0.0076}

\newcommand{\ValClustMathCGDirVsMajPHolm}{0.0076}

\newcommand{\ValFactUngDirAcc}{32.1\%}
\newcommand{\ValFactUngLatAcc}{35.7\%}
\newcommand{\ValFactCGDirAcc}{41.4\%}
\newcommand{\ValFactCGLatAcc}{40.0\%}
\newcommand{\ValFactGateLiftPP}{+9.3}

\newcommand{\ValFactGateLiftP}{0.0072}
\newcommand{\ValFactGateLiftPHolm}{0.0288}

\newcommand{\ValFactCGLatVsUngLatPP}{+4.3}

\newcommand{\ValFactCGLatVsUngLatPHolm}{0.9224}
\newcommand{\ValFactCGLatVsCGDirCI}{[-7.9, +5.0]}
\newcommand{\ValFactCGLatVsCGDirP}{0.8318}

\newcommand{\ValFactCriticUngPct}{36.0\%}
\newcommand{\ValFactCriticCGPct}{17.7\%}

\newcommand{\ValArxivGptPartialN}{8}
\newcommand{\ValArxivGptPartialEarly}{3}
\newcommand{\ValArxivGptStrongEarly}{2}
\newcommand{\ValArxivGptModEarly}{1}
\newcommand{\ValArxivGptPartialUsd}{\$0.90}
\newcommand{\ValArxivGptAmsSolved}{7}
\newcommand{\ValArxivGptAmsUsd}{\$24.61}
\newcommand{\ValArxivGptAmsTurns}{1{,}613.4}
\newcommand{\ValShaSuiteOne}{\texttt{95654afee61b}}
\newcommand{\ValShaSuiteTwo}{\texttt{977d36a30c98}}
\newcommand{\ValShaTrialOneTwoThree}{\texttt{7889a6157887}}
\newcommand{\ValShaTrialThreeB}{\texttt{469b9cd63f1b}}
\newcommand{\ValShaProspectiveDataset}{\texttt{ac173136182b}}
\newcommand{\ValShaHaiku}{\texttt{6003f003a3c4}}
\newcommand{\ValShaSonnet}{\texttt{a4ac5088af91}}
\newcommand{\ValShaGptSlice}{\texttt{f09c2d86c297}}
\newcommand{\ValShaGold}{\texttt{c64aa38ea17d}}
\newcommand{\ValShaPrereg}{\texttt{0e6a5a4453ce}}
\newcommand{\ValNHardBudgetTotal}{2{,}560}
\newcommand{\ValNHardBudgetNineB}{2{,}260}
\newcommand{\ValNHardBudgetThreeTwoB}{300}
\newcommand{\ValHardBudgetOvershoots}{1}
\newcommand{\ValTOneDirPoolOnAcc}{37.9\%}
\newcommand{\ValTOneDirPoolOnK}{53}
\newcommand{\ValTOneDirPoolOffAcc}{36.4\%}
\newcommand{\ValTOneDirPoolOffK}{51}

\newcommand{\ValTOneDirPoolP}{0.5000}
\newcommand{\ValTOneDirPoolTokSave}{13.8\%}
\newcommand{\ValTOneDirPoolWallSave}{12.0\%}

\newcommand{\ValTOneDirLcbRegAvoid}{2}

\newcommand{\ValTOneLatPoolTokSave}{12.8\%}

\newcommand{\ValTOneLatPoolP}{1.0000}
\newcommand{\ValTTwoMathThreeCGDirAcc}{33.8\%}

\newcommand{\ValTTwoMathThreeCGLatAcc}{31.2\%}
\newcommand{\ValTTwoMathThreeAdaptAcc}{27.5\%}
\newcommand{\ValTTwoMathThreeAmsHardAcc}{26.2\%}
\newcommand{\ValTTwoMathThreeAmsWideAcc}{30.0\%}
\newcommand{\ValTTwoMathThreeMajAcc}{31.2\%}

\newcommand{\ValTTwoMathOneCGLatAcc}{27.5\%}

\newcommand{\ValTTwoMathOneCGLatWall}{554\,s}
\newcommand{\ValTTwoMathOneAdaptWall}{1143\,s}

\newcommand{\ValTTwoLcbOneAmsHardAcc}{41.7\%}

\newcommand{\ValTTwoLcbOneCGDirAcc}{36.7\%}

\newcommand{\ValTTwoLcbOneCGDirVsAmsHardPHolm}{1.0000}

\newcommand{\ValTThreeCGDirAcc}{78.3\%}

\newcommand{\ValTThreeCGDirWall}{599.5\,s}
\newcommand{\ValTThreeCGLatAcc}{76.7\%}

\newcommand{\ValTThreeCGLatWall}{576.5\,s}
\newcommand{\ValTThreeAdaptAcc}{76.7\%}

\newcommand{\ValTThreeAmsHardAcc}{66.7\%}

\newcommand{\ValTThreeCGDirVsAmsP}{0.0391}
\newcommand{\ValTThreeCGDirVsAmsPHolm}{0.1172}
\newcommand{\ValTThreeCGDirVsAdaptP}{1.0000}
\newcommand{\ValTThreeCGDirVsAdaptCI}{[-8.3, +13.3]}

\newcommand{\ValTThreeWallRatioAdapt}{1.8$\times$}
\newcommand{\ValTThreeCGLatWallRatioAdapt}{1.9$\times$}
\newcommand{\ValTThreeBCGDirAcc}{76.7\%}

\newcommand{\ValTThreeBCGDirWall}{1367\,s}
\newcommand{\ValTThreeBCGLatAcc}{78.3\%}
\newcommand{\ValTThreeBCGLatK}{47}
\newcommand{\ValTThreeBCGLatWall}{1245\,s}
\newcommand{\ValTThreeBAdaptAcc}{71.7\%}

\newcommand{\ValTThreeBAdaptWall}{2368\,s}
\newcommand{\ValTThreeBWaveAcc}{73.3\%}

\newcommand{\ValTThreeBWaveWall}{1152\,s}
\newcommand{\ValTThreeBAmsHardAcc}{76.7\%}

\newcommand{\ValTThreeBAmsHardWall}{2003\,s}

\newcommand{\ValTThreeBCGLatVsAdaptP}{0.2891}

\newcommand{\ValTThreeBWallRatioAdapt}{1.7$\times$}
\newcommand{\ValTThreeBCGLatWallRatioAdapt}{1.9$\times$}

\newcommand{\ValPostFreezeCGDirVsMajP}{0.0075}
\newcommand{\ValPostFreezeCGDirVsAmsP}{0.0347}
\newcommand{\ValPostFreezeCGLatVsAmsP}{0.1078}
\newcommand{\ValTTwoOnePoolCGDirVsMajPP}{+2.1}
\newcommand{\ValTTwoOnePoolCGDirVsMajP}{0.6636}
\newcommand{\ValTTwoThreePoolCGDirVsMajPP}{+0.7}
\newcommand{\ValTTwoThreePoolCGDirVsMajP}{1.0000}
\newcommand{\ValTTwoOnePoolCGDirVsWavePP}{+4.3}
\newcommand{\ValTTwoOnePoolCGDirVsWaveP}{0.2632}
\newcommand{\ValTTwoThreePoolCGDirVsWavePP}{+2.9}
\newcommand{\ValTTwoThreePoolCGDirVsWaveP}{0.5235}
\newcommand{\ValWallRatioMin}{1.5$\times$}
\newcommand{\ValNZenodoTotal}{28}
\newcommand{\ValNZenodoClosed}{13}
\newcommand{\ValNZenodoSubcase}{15}
\newcommand{\ValNZenodoPureLean}{27}
\newcommand{\ValNZenodoLeanFull}{8}
\newcommand{\ValNZenodoLeanCore}{18}
\newcommand{\ValNZenodoLeanAxiom}{2}
\newcommand{\ValNZenodoDomains}{6}
\newcommand{\ValNZenodoAlphaEvolve}{5}
\newcommand{\ValNZenodoFrontierMath}{1}
\newcommand{\ValNZenodoCoveringLit}{10}
\newcommand{\ValNZenodoClassical}{12}
\newcommand{\ValNZenodoPOStar}{10}
\newcommand{\ValNZenodoPONo}{18}
\newcommand{\ValZenodoWallMedian}{3.8\,h}
\newcommand{\ValZenodoWallMin}{1.6\,h}
\newcommand{\ValZenodoWallMax}{15.7\,h}

\title{\textbf{Consensus-Gated Lateral Prompting for Mathematical Discovery}}
\author{Matteo Fischetti\\[4pt]
\small Department of Information Engineering (DEI), University of Padova, Italy\\
\small \texttt{matteo.fischetti@unipd.it}}
\date{December 10, 2026}

\begin{document}
\maketitle

\begin{abstract}
Frontier large language models (LLMs) can execute deep mathematical reasoning, yet they routinely become trapped in familiar ``idea basins.'' We present \emph{Consensus-Gated Lateral Prompting} (\texttt{CG-Lateral}), a reproducible black-box multi-agent protocol (code, skill specification, and verified open-weight logs at \url{https://github.com/mfischetti-arch/cg-lateral}) separating two complementary layers: (i)~verification-disciplined orchestration combining parallel waves, counterexample-only auditing, hard answer quarantine versus conditional framing \emph{tabu} memory, and---for open conjectures---a cumulative certified ledger with parallel cross-family dual auditing; and (ii)~stall-gated de Bono Provocation Operations (\texttt{PO}). Deployed on frontier Google Gemini, Anthropic Claude, and OpenAI GPT models available to the public as of December~6, 2026 across instances from AlphaEvolve, FrontierMath, geometric covering catalogues, and classical conjecture lists, the open-research protocol yielded a curated existence case series of \ValNZenodoTotal{} Zenodo preprints (\ValNZenodoClosed{} closed instances, \ValNZenodoSubcase{} proved subcases; median active wall-clock \ValZenodoWallMedian{}; author-logged \texttt{PO} attribution on \ValNZenodoPOStar{}/\ValNZenodoTotal{}). Every archive carries a Lean~4 kernel check (\ValNZenodoPureLean{} zero-dependency Pure Lean~4.36.0; 7 pure plus 1 Mathlib/\texttt{native\_decide} full discrete statements, \ValNZenodoLeanCore{} finite/algebraic certificate cores, \ValNZenodoLeanAxiom{} axiomatic interfaces with external DRAT checkers). Five end-to-end journeys trace verbatim cues, audit catches, and Lean~4 formalization alongside non-\texttt{PO} contrast cases. Controlled open-weight ablations (\texttt{Qwen3.5-9B}, \texttt{Qwen3-32B-FP8}; \ValNHardBudgetTotal{} strict matched-cap runs plus \ValNTotal{} non-matched nominal-budget evaluations per method) show that under matched caps accuracy differences versus \texttt{Adaptive-Consistency}, \texttt{Wave44-Simple}, and \texttt{Maj@8} are non-significant (not replicating the nominal Block~1 lead over \texttt{Maj@8}), static automated \texttt{PO} templates remain indistinguishable from zero, and 4-wide wave parallelism cuts solver latency by \ValWallRatioMin{}--$2.1\times$ relative to sequential \texttt{Adaptive-Consistency} (while remaining slower than verification-free \texttt{Maj@8} and \texttt{Wave44-Simple}).
\end{abstract}

\noindent\textbf{Keywords:} Mathematical discovery $\cdot$ Multi-agent orchestration $\cdot$ Lateral thinking $\cdot$ Tabu search $\cdot$ Consensus gating $\cdot$ Test-time scaling $\cdot$ Lean~4 verification

\medskip

\section{Introduction}
\label{sec:intro}

Recent progress in test-time scaling has shifted the boundary of what large language models (LLMs) can achieve on difficult mathematical problems. At one extreme sits independent repeated sampling: evaluating a single attempt (\texttt{Pass@1}), or drawing $k$ independent chains of thought and selecting the modal answer (\texttt{Maj@k}, self-consistency~\cite{wang2023selfconsistency}; e.g., \texttt{Maj@8} for $k=8$). At the opposite extreme sit structured multi-agent organizations such as OpenAI's multi-agent prompt for the Cycle Double Cover Conjecture~\cite{openai2026cdc_prompt} (paired with its Lean~4 formalization~\cite{openai2026cdclean}) and \emph{Agent Management Science} (AMS)~\cite{lattimer2026ams_blog,lattimer2026ams}, which coordinate parallel exploration, blocking of stalled approaches, and adversarial proof checking over extended budgets.

Both extremes expose clear structural bottlenecks. Independent sampling repeatedly falls into the same conceptual attractor---an ``idea basin''---reproducing identical textbook framings and identical subtle errors across parallel draws. Conversely, rigid verification-heavy pipelines can over-invest limited budgets in critiquing weak early drafts, allow conservative reviewers to discard valid answers over minor presentation gaps, or prematurely abandon an unrefuted mathematical claim once its first proof draft stalls.

More than half a century ago, Edward de Bono~\cite{debono1970,debono1972} studied the human analogue of conceptual fixation under the name of \emph{lateral thinking}, introducing the \emph{Provocation Operation} (\texttt{PO}): a deliberately counter-intuitive or inverted statement used not as a literal assertion to be proved or disproved, but as a stepping stone to force movement into a new representation. In combinatorial optimization, closely related escape mechanisms are classical: conditional diversification and short-term memory in Fred Glover's \emph{Tabu Search}~\cite{glover1989tabu}, and systematic neighborhood shaking in \emph{Variable Neighborhood Search} (VNS)~\cite{mladenovic1997vns}. Building on an earlier qualitative note on lateral prompting~\cite{fischetti2026lateral}, we formalize and evaluate \emph{Consensus-Gated Lateral Prompting} (\texttt{CG-Lateral}), releasing the full skill specification, benchmark harness, and raw logs at \url{https://github.com/mfischetti-arch/cg-lateral}.

A central theme of this paper is the strict, honest separation between two distinct mechanisms:
\begin{enumerate}[leftmargin=*, itemsep=2pt]
  \item \textbf{The \texttt{CG-Lateral} orchestration architecture:} parallel wave exploration, zero-call consensus gating on bounded benchmarks (disabled on open conjectures to prevent false consensus), counterexample-only fresh-context auditing, hard answer quarantine separated from soft framing tabu, and---at the research frontier---a cumulative certified ledger, parallel cross-family dual auditing (zero shared context across providers), zero-float exact Python verification, and Lean~4 formalization (zero-dependency Pure Lean~4.36.0 across 27 of 28 archived records).
  \item \textbf{The lateral provocation operator (\texttt{PO}):} a high-variance, stall-gated perturbation analogous to shaking in VNS or conditional diversification in Tabu Search. Crucially, a \texttt{PO} cue is not a self-contained solver. Extracting a mathematically valid reformulation from a paradoxical or inverted cue is hypothesized to require an underlying model with sufficient abstraction capability.
\end{enumerate}

\subsection{Summary of Main Findings}
\label{sec:glance}

Before detailing the protocol and empirical evidence, four concise findings frame the paper:
\begin{enumerate}[leftmargin=*, itemsep=3pt]
  \item \textbf{\ValNZenodoTotal{} proofs with Lean-checked certificates.} Evaluated as a curated existence case series on hard open-problem instances drawn from established mathematical-discovery repositories (DeepMind's AlphaEvolve 67-problem suite~\cite{georgiev2025alphaevolve}, Epoch AI's FrontierMath~\cite{epoch2026frontiermath}, canonical geometric covering catalogues~\cite{tarnaigaspar1995,melissenschuur1996,nurmelaostergard2000,zong2010hadwiger,yu2023simplices}, and classical open conjectures), the open-research \texttt{CG-Lateral} protocol---executed on frontier Google Gemini, Anthropic Claude, and OpenAI GPT models available to the public as of December~6, 2026---produced \ValNZenodoTotal{} publicly archived Zenodo preprints across \ValNZenodoDomains{} domains (\ValNZenodoClosed{} fully closed instances and \ValNZenodoSubcase{} proved subcases of broader open conjectures, excluding 10 exploratory preprints listed in Table~\ref{tab:app_excluded10}), with median active wall-clock \ValZenodoWallMedian{} per instance, Lean~4 kernel checks on all \ValNZenodoTotal{} records (\ValNZenodoPureLean{} Pure Lean~4.36.0; \ValNZenodoLeanFull{} full discrete statements, \ValNZenodoLeanCore{} finite/algebraic certificate cores, \ValNZenodoLeanAxiom{} axiomatic interfaces with external DRAT verification), and author-logged \texttt{PO} attributions on \ValNZenodoPOStar{}/\ValNZenodoTotal{} instances (Section~\ref{sec:discovery} and Table~\ref{tab:app_zenodo28}).
  \item \textbf{Five step-by-step discovery journeys illustrate the complementary roles of \texttt{PO} and cross-family auditing.} Section~\ref{sec:po_cases} walks through five end-to-end trajectories---unit square disk coverings ($n=8,9$ with pheromone \texttt{PO} and $n=10$, open $>30$~years, via the same reduction without new \texttt{PO}), Frankl's conjecture at height five (pure metaphorical \texttt{PO}), packing $n=6,7$ unit hexagons (counter-claim \texttt{PO}), the Hirsch polytope-diameter bound $\Delta(4,13)\le 9$ (maximum diameter of any 4-polytope with 13 facets; without \texttt{PO}, where cross-family auditing exposed a connectivity bug and generalized the proof to all triangulated 3-spheres), and Hadwiger simplex coverings plus a rejected-\texttt{PO} contrast case on self-convolution $C_2$---documenting verbatim cues, audit catches, and Lean~4 formalization times.
  \item \textbf{Controlled open-weight ablations clarify what scales on compact models.} Across \ValNTotal{} non-matched nominal-budget evaluations per method (Block~1) and \ValNHardBudgetTotal{} strict matched-cap runs (Block~2) on \texttt{Qwen3.5-9B} and \texttt{Qwen3-32B-FP8} (Section~\ref{sec:ablations}), 4-wide wave parallelism cuts solver wall-clock time by \ValWallRatioMin{}--$2.1\times$ relative to sequential \texttt{Adaptive-}\allowbreak\texttt{Consistency} by construction (while verification-free \texttt{Maj@8} and \texttt{Wave44-Simple} remain faster in every Block~2 cell). In Block~1, \texttt{CG-Direct} outperforms \texttt{Maj@8} and \texttt{AMS-Adapter} under deduplicated clustered inference, and in the post-freeze Block~1 slice (\texttt{Confirm60} plus checkpoint transfer to \texttt{MathArena-32B}, $N=140$) \texttt{CG-Direct} beats \texttt{Maj@8} ($p = \ValPostFreezeCGDirVsMajP{}$, $p_{\mathrm{Holm}} = 0.0302$) while leads over \texttt{AMS-Adapter} ($p_{\mathrm{Holm}} = 0.0927$) and \texttt{CG-Lateral} vs.\ \texttt{Maj@8}/\texttt{AMS-Adapter} ($p_{\mathrm{Holm}} = 0.0927 / 0.1078$) are not significant after Holm correction. Crucially, Block~2 did not replicate the Block~1 advantage over \texttt{Maj@8} ($p = \ValTTwoOnePoolCGDirVsMajP{}$ at 160k, $p = \ValTTwoThreePoolCGDirVsMajP{}$ at 320k) or yield significant accuracy separation on the pre-specified primary contrasts against \texttt{Adaptive-Consistency} and \texttt{Wave44-Simple} ($p_{\mathrm{Holm}} = 1.0000$ across all cells), and static automated \texttt{PO}/Tabu prompts yield $-1.4$~pp (95\% CI \ValFactCGLatVsCGDirCI{}, $p = \ValFactCGLatVsCGDirP{}$), leaving effects up to $\pm 5$--$8$~pp of either sign open.
  \item \textbf{Shallow consensus fails on deceptive research attractors.} Bounded diagnostic trials on \texttt{ArXivMath} expose a \emph{false-consensus early-stop trap} in which shallow single-shot solvers converge independently to the same wrong answer, explaining why the open-research regime disables shallow early stopping and relies on fresh-context cross-family auditing plus formal Lean~4 verification.
\end{enumerate}

The remainder of the paper is organized as follows. Section~\ref{sec:protocol} specifies the \texttt{CG-Lateral} protocol, its automated \texttt{PO} generation rules, and its open-research verification architecture. Section~\ref{sec:related} positions the protocol relative to \texttt{cdc\_prompt}, AMS, FunSearch, AlphaEvolve, AlphaGeometry, and test-time reasoning methods. Section~\ref{sec:discovery} presents the curated \ValNZenodoTotal{}-instance open-problem portfolio with per-instance wall-clock, audit, and \texttt{PO} telemetry. Section~\ref{sec:po_cases} traces five end-to-end discovery journeys. Section~\ref{sec:ablations} reports our controlled open-weight ablations and bounded \texttt{ArXivMath} diagnostics. Some conclusions are finally drawn in Section~\ref{sec:conclusions}.

\section{The \texttt{CG-Lateral} Protocol}
\label{sec:protocol}

Our protocol treats each underlying LLM strictly as a black box equipped with an isolated local execution environment (Python with exact integer/rational/symbolic libraries and, when formalizing theorems, a Lean~4 kernel). We first specify the bounded two-wave protocol used in our controlled benchmarks, then detail the quarantine, tabu, stall-gating, and automated \texttt{PO} generation rules, and finally present the open-research verification architecture used on hard library instances.

\subsection{Two-Wave Architecture and Consensus Gating}
\label{sec:arch}

Figure~\ref{fig:arch} illustrates the bounded two-wave workflow, and Algorithm~\ref{alg:cg_lateral} states its exact decision rules. Two design principles govern its budget allocation:

\begin{figure}[htbp]
  \centering
  \includegraphics[width=\textwidth]{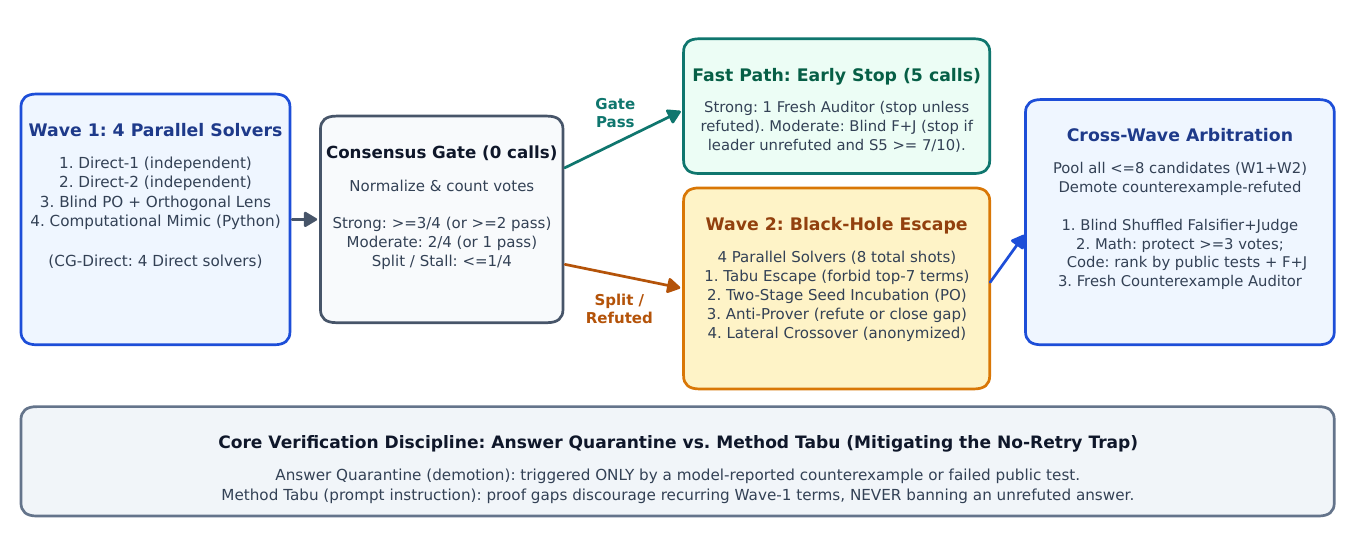}
  \caption{Bounded two-wave workflow of \texttt{CG-Lateral}. Wave~1 launches four parallel solvers and routes their outputs through a zero-call consensus gate. Strong or moderate unrefuted consensus triggers early stopping after 5 role invocations; split or refuted cases trigger Wave~2 (Black-Hole Escape) followed by cross-wave arbitration. Answer Quarantine requires a model-reported counterexample (math) or failed public test (coding), whereas proof gaps trigger only prompt-level Method Tabu.}
  \label{fig:arch}
\end{figure}

\begin{figure}[htbp]
\centering
\fbox{%
\begin{minipage}{0.95\textwidth}
\small
\refstepcounter{algorithm}\label{alg:cg_lateral}%
\textbf{Algorithm~\thealgorithm: Bounded Consensus-Gated Lateral Prompting (\texttt{CG-Lateral})}\\[3pt]
\textbf{Input:} Problem statement $P$, domain $d \in \{\text{math}, \text{coding}\}$, role-call cap $C_{\max}=11$, provocation switch $\pi \in \{\text{on}, \text{off}\}$, gate mode $g \in \{\text{nominal (Block~1)}, \text{hardened (Block~2)}\}$. Soundness scores satisfy $S_5 \in [0, 10]$.\\
\textbf{Output:} Final answer $\hat{a}$.
\begin{enumerate}[leftmargin=18pt, itemsep=2pt, topsep=3pt]
  \item \textbf{Wave~1 (4 parallel solvers):} Launch four independent solvers with local Python access. If $\pi = \text{on}$, assign roles \texttt{Direct-1}, \texttt{Direct-2}, \texttt{Blind-PO} (de Bono cue + orthogonal paradigm lens), and \texttt{Mimic} (small-$N$ computational pre-filter). If $\pi = \text{off}$ (\texttt{CG-Direct}), assign four independent \texttt{Direct} solvers.
  \item \textbf{Zero-call consensus gate:} Normalize extracted answers (exact symbolic/numeric key for math; executable public-test pass count for coding) and identify the leading candidate $a_1$ with support $m_1$ (breaking ties deterministically by slot order). Classify into \emph{Strong} ($m_1 \ge 3$ on math, or $\ge 2$ passing all public tests on coding), \emph{Moderate} ($m_1 = 2$ on math, or $1$ passing all public tests on coding), or \emph{Split} ($m_1 \le 1$ on math, or $0$ passing all public tests on coding).
  \item \textbf{Gated Wave-1 verification ($\le 1$ role invocation):}
    \begin{itemize}[leftmargin=14pt, itemsep=1pt, topsep=1pt]
      \item \emph{Strong:} Run one fresh-context Counterexample-Only Auditor (zero prior conversation history). If no model-reported counterexample JSON flag and explanation is returned---and, in hardened mode, the JSON block is parseable (whereas nominal mode defaults to early stop on missing/unparseable JSON)---\textbf{return} $a_1$ (early stop at 5 role invocations); if refuted or unparseable, add any refuted $a_1$ to quarantine set $\mathcal{Q}$ and pass the auditor's diagnosis as failure report $F$ to Wave~2.
      \item \emph{Moderate:} Run one combined Blind Adversarial Falsifier and Comparative Judge on shuffled anonymous labels (\texttt{Cand-A..D}) and add any refuted key/label to $\mathcal{Q}$. On math, \textbf{return} $a_1$ if $a_1 \notin \mathcal{Q}$, the judge selects $a_1$, and $S_5(a_1) \ge 7$. On coding, \textbf{return} the public-test leader $a_1$ if it passes all public tests, $a_1 \notin \mathcal{Q}$, and $S_5 \ge 7$ holds on the judge's top candidate (nominal mode) or specifically on $a_1$'s own score $S_5(a_1) \ge 7$ (hardened mode). Otherwise pass the judge/falsifier critique as failure report $F$ to Wave~2.
      \item \emph{Split:} Skip judging and auditing; run one diagnostic Falsifier solely to collect model-reported counterexamples (added to $\mathcal{Q}$) and a concise failure report $F$.
    \end{itemize}
  \item \textbf{Wave~2 --- Black-Hole Escape (4 parallel solvers):} Extract the top 7 recurring domain terms $\mathcal{T}$ from Wave~1 (prompt-level Method Tabu~\cite{glover1989tabu}, without post-hoc lexical enforcement). Launch four parallel solvers (8 total solver shots) given $(P, F)$: if $\pi = \text{on}$, run \texttt{Tabu-Escape} (instructed to avoid $\mathcal{T}$), \texttt{Seed-Incubation} (abstract \texttt{PO} mechanism mapped onto $P$), \texttt{Anti-Prover} (attack $a_1$ via counterexamples when a Wave-1 leader exists, or run an independent adversarial derivation otherwise; if unrefuted, close its proof gap), and \texttt{Crossover-PO} (recombine up to two anonymized Wave-1 sketches); if $\pi = \text{off}$, run four independent clean-slate retries informed by $F$.
  \item \textbf{Cross-wave arbitration ($\le 2$ role invocations):} Pool all valid candidates across Waves~1 and~2 (if a hard token cap expires before arbitration can run, select directly from the already-collected pool by pooled vote count / public-test pass count; if no extractable candidate exists, return empty) and run one Blind Falsifier+Judge on up to four top distinct candidates. On math, let $v(a)$ denote the pooled vote count of candidate key $a$ across all eight Wave~1 and Wave~2 solvers, and rank distinct keys lexicographically by (i)~$a \notin \mathcal{Q}$ (demoting quarantined keys strictly below unrefuted keys, retained only as last-resort fallback if every key is refuted), (ii)~strong cross-wave consensus $v(a) \ge 3$ (and vote count $v(a)$), (iii)~moderate consensus $v(a) \ge 2$, (iv)~judge selection with $S_5 \ge 7$, and (v)~raw $S_5$, $v(a)$, and deterministic slot order. On coding, retain candidates with maximum public-test pass count, exclude labels flagged by the Wave-2 Falsifier+Judge (falling back to all if every label is flagged), and rank by judge selection, $S_5$, and Wave-2 preference. Run one final fresh-context Counterexample-Only Auditor on the top finalist (no extra retry call inside the $C_{\max}=11$ cap); fall back to the runner-up only if refuted and a runner-up exists (otherwise returning the lone finalist marked as refuted). \textbf{Return} $\hat{a}$.
\end{enumerate}
\end{minipage}}
\end{figure}

First, \emph{budget allocation favors parallel solving over sequential critique}: up to 8 of 11 role calls go to independent solving and only 1 to 3 to verification. Whenever Wave~1 splits, no calls are spent judging weak drafts. Instead, the protocol extracts a compact failure diagnosis and invests immediately in four fresh Wave-2 attempts. Second, \emph{counterexample-only auditing protects valid consensus}: reviewers cannot overturn a candidate on stylistic grounds, and cross-wave mathematical consensus ($v(a) \ge 3$) takes priority over judge preferences among unrefuted candidates, mitigating single-model self-preference~\cite{panickssery2024self}. On mathematics, refutations in Algorithm~\ref{alg:cg_lateral} are model-reported counterexamples (checked inside the reviewer's Python sandbox when invoked). On coding, public sample tests act as an executable quarantine oracle. Setting $\pi = \text{off}$ yields \texttt{CG-Direct}, replacing all four Wave-1 and Wave-2 lateral prompt templates simultaneously with uniform direct prompts under the same two-wave gating geometry.

\subsection{Answer Quarantine, Conditional Method Tabu, Stall Gating, and Automated \texttt{PO}}
\label{sec:gates}

A recurring flaw in naive sequential deduplication pipelines is discarding an entire candidate answer or theorem statement as soon as its first proof draft exhibits a gap, rather than retiring only the defective derivation path. Echoing Glover's separation between tabu restrictions and aspiration criteria~\cite{glover1989tabu}, \texttt{CG-Lateral} enforces a strict boundary between two forms of memory:
\begin{itemize}[leftmargin=*, itemsep=2pt]
  \item \textbf{Hard Answer/Claim Quarantine ($\mathcal{Q}$):} Demoting an answer or mathematical claim is permitted \emph{only} when an explicit counterexample, logical contradiction, or failing executable test refutes it.
  \item \textbf{Conditional Method Tabu ($\mathcal{T}$):} When a derivation stalls without a counterexample, the unrefuted claim remains open while the dominant stalled framing terms or coordinate system are placed into a prompt-level Method Tabu list, prompting alternative representations without banning valid claims.
\end{itemize}

Applying \texttt{PO} and Method Tabu unconditionally introduces avoidable overhead whenever direct progress is already underway or when the bottleneck is purely syntactic. We therefore govern provocation and tabu activation by two zero-call gates (summarized in Appendix~\ref{app:skill}): (i)~a \emph{Stall-Type Gate}, which distinguishes \emph{conceptual mathematical stalls} (missing structural bridge, counterexample refutation, or repeated failure to reduce proof obligations, where \texttt{PO} and conceptual Method Tabu activate) from \emph{formalization or API friction} (sound mathematical proof failing only on Lean~4 tactics or library names, where direct interactive repair runs without Method Tabu); and (ii)~a \emph{Progress/Stall Gate}, which compares relative scalar improvement against a threshold $\tau$ (default $\tau = 5 \times 10^{-5}$) and applies Method Tabu only after an incumbent paradigm stagnates rather than while it is still improving. In OR terms, \texttt{PO} thus functions strictly as a conditional diversification or VNS shaking operator~\cite{glover1989tabu,mladenovic1997vns}---never as a blanket replacement for direct reasoning.

\paragraph{How provocations are generated (zero human-authored mathematical hints).}
To remove any ambiguity about whether provocations encode hidden human proof hints, \texttt{CG-Lateral} uses two automated generation regimes, neither of which relies on human-authored mathematical hints (human involvement is restricted to selecting benchmark library targets, configuring policies/quotas, and approving final archive releases):
\begin{enumerate}[leftmargin=*, itemsep=2pt]
  \item \emph{Deterministic blind pool (controlled benchmarks, Section~\ref{sec:ablations}):} each \texttt{PO} slot draws a structural metaphor from a fixed 12-word pool (\texttt{hinge}, \texttt{sieve}, \texttt{shadow}, \texttt{prism}, \texttt{pendulum}, \texttt{ledger}, \texttt{loom}, \texttt{compass}, \texttt{ballast}, \texttt{echo}, \texttt{keystone}, \texttt{crucible}) paired with one of four fixed domain-level orthogonal lenses, selected automatically via \texttt{SHA-256(problem\_id:offset)}---completely blind to the problem statement (Appendix~\ref{app:prompts}).
  \item \emph{Autonomous agent-generated cues (open-research workflow, Sections~\ref{sec:discovery}--\ref{sec:po_cases}):} when a proof attempt stalls on an open instance, the orchestrating LLM agent generates a \texttt{PO} cue autonomously in one of three forms: a \emph{pure metaphor} containing no mathematical terminology, a \emph{pheromone cue} (a trace clue lifted directly from a numerical anomaly in a solver log, such as identically zero dual weights), or a \emph{counter-claim / representation-inversion cue} formulated by the agent to test the opposite of the conjectured bound or invert the stalled coordinate system. Execution follows a three-step \emph{Interpret $\to$ Act $\to$ Choose} loop: propose two distinct technical readings, run the cheapest computational or counterexample test, and keep only readings that change a concrete decision.
\end{enumerate}

\subsection{Open-Research Verification Architecture}
\label{sec:open_arch}

Transitioning from competition problems to open research conjectures changes the failure geometry: shallow single-shot solvers can converge independently on the same deceptive heuristic attractor (Section~\ref{sec:ablations}). In the open-research regime of \texttt{CG-Lateral}, shallow consensus early stopping is disabled completely and replaced by four mandatory verification anchors:
\begin{enumerate}[leftmargin=*, itemsep=2pt]
  \item \textbf{Cumulative \texttt{CERTIFIED\_LEDGER}:} An append-only ledger records verified lemmas (with exact hypotheses and verification provenance) alongside quarantined false sub-claims, preventing multi-wave loops from recycling disproved arguments.
  \item \textbf{Parallel cross-family dual auditing (fresh context, no shared chat history):} Candidate proofs and manuscripts are audited simultaneously by two distinct frontier model families (drawn from Gemini, Claude, and GPT, independent of the primary solver family) starting from brand-new contexts with zero prior conversation history (\texttt{no fork}), under an asymmetric quorum rule: \emph{either} auditor can immediately quarantine a claim via a concrete counterexample (OR-quarantine), whereas ledger acceptance and release require independent approval with zero blocking or major findings from \emph{both} families (AND-accept).
  \item \textbf{Zero-float executable verification:} Computational certificates are checked by standalone Python standard-library verifiers using exact integer or rational arithmetic (\texttt{int}, \texttt{Fraction}, exact interval/Farkas bounds; zero floating-point operations in certified inequalities), cross-checked under both standard execution and assertion-stripped (\texttt{python -O}) modes.
  \item \textbf{Lean~4 formal kernel verification and explicit formalization scope:} Every instance in our curated portfolio carries a Lean~4 kernel check verified end-to-end by \texttt{lake build} and \texttt{leanchecker} (the standalone Lean~4 kernel type-checker). Aside from the early Frankl height-5 archive (Record~15~\cite{fischetti2026frankl}, which imports Mathlib and uses \texttt{native\_decide} in \nolinkurl{Case2Certificate.lean}), all \ValNZenodoPureLean{} other records enforce standalone zero-dependency Pure Lean toolchain \texttt{v4.36.0} (zero Mathlib dependencies, zero \texttt{sorry}, zero \texttt{native\_decide}, and core axioms \texttt{propext}, \texttt{Classical.choice}, and \texttt{Quot.sound} only). Because zero-dependency Pure Lean~4 does not construct $\mathbb{R}$ or continuous analysis, we distinguish three explicit verification scopes in Table~\ref{tab:app_zenodo28}: \emph{Full} (\ValNZenodoLeanFull{} discrete/combinatorial records whose main theorem statement and proof are formalized end-to-end in Lean~4); \emph{Core} (\ValNZenodoLeanCore{} continuous-geometric or analytic records whose finite/exact integer--rational certificate core---KKT/Farkas dualities, exact interval bounds, algebraic identities, and combinatorial case reductions---is kernel-checked in Pure Lean~4, while the reduction from continuous $\mathbb{R}^n$ geometry to the discrete certificate rests on the cross-family-audited mathematical paper); and \emph{Axiom} (\ValNZenodoLeanAxiom{} Hirsch records whose Pure Lean~4 layer mechanizes the reduction from an axiomatic 3-sphere interface to SAT unsatisfiability, paired with a standalone Python RUP checker validating the binary DRAT proof traces).
\end{enumerate}

\section{Related Work}
\label{sec:related}

We position \texttt{CG-Lateral} against four closely related lines of work.

\paragraph{Open-conjecture prompting (\texttt{cdc\_prompt}) and AMS.}
OpenAI's July~2026 multi-agent prompt for the Cycle Double Cover Conjecture~\cite{openai2026cdc_prompt} (paired with its Lean~4 formalization~\cite{openai2026cdclean}) anticipates several heuristics aligned with lateral exploration---instructing an orchestrator to maintain insulated parallel portfolios (up to 64 agents over at least 8 hours), forbid stalled approach families, delay cross-pollination, run adversarial checks, and avoid premature termination. AMS~\cite{lattimer2026ams_blog,lattimer2026ams} likewise leverages counterfactual verbalized sampling (\texttt{CFVS}), team partitioning, state-archive backtracking, and high-effort verification to lift \texttt{ArXivMath} solve rates from 4/23 (\texttt{Lone Run 1}) and 8/23 (\texttt{Lone Best-of-$k$}) to 13/23 (\texttt{Team 4}) and 18/23 (78.3\%, full AMS). Our contribution complements both works by providing an explicit, open-source, versioned protocol separating hard quarantine from conditional Method Tabu, \ValNZenodoTotal{} proofs with Lean-checked certificates (Section~\ref{sec:discovery}), transparent step-by-step discovery journeys (Section~\ref{sec:po_cases}), and controlled open-weight ablations (Section~\ref{sec:ablations}).

\paragraph{Evolutionary, neuro-symbolic, and formal theorem-proving systems.}
FunSearch~\cite{romeraparedes2024funsearch} and AlphaEvolve~\cite{novikov2025alphaevolve,georgiev2025alphaevolve} couple LLMs with evolutionary program search (echoing quality--diversity archives such as MAP-Elites~\cite{mouret2015mapelites}) and symbolic generalization across 67 mathematical problems, while AlphaGeometry~\cite{trinh2024alphageometry}, DeepSeek-Prover~\cite{xin2024deepseekprover}, and AlphaProof~\cite{hubert2025alphaproof} train specialized neural models or reinforcement-learning search agents for Olympiad geometry and formal Lean~4 theorem proving. \texttt{CG-Lateral} operates in a complementary, general-purpose black-box regime requiring no task-specific training, focusing on deductive proof construction, exact dual reductions, cross-family adversarial auditing, and standalone Pure Lean~4 certificate checking.

\paragraph{Test-time scaling, parallel sampling, and metaheuristics.}
Self-consistency (\texttt{Maj@k})~\cite{wang2023selfconsistency}, Adaptive-\allowbreak Consistency~\cite{aggarwal2023adaptive}, repeated-sampling scaling laws~\cite{brown2024monkeys}, compute-optimal test-time allocation~\cite{snell2024scaling}, and Agent Forest sampling-and-voting (\emph{More Agents Is All You Need}~\cite{li2024moreagents}) scale inference by pooling parallel draws or adapting search depth to difficulty, while Tree of Thoughts~\cite{yao2023tot}, Self-Refine~\cite{madaan2023selfrefine}, Reflexion~\cite{shinn2023reflexion}, and Multi-Agent Debate~\cite{du2024debate} structure search, critique, and inter-agent discussion. Consistent with~\cite{li2024moreagents,brown2024monkeys}, our Block~2 matched-cap benchmarks show that simple parallel sampling (\texttt{Maj@8}, \texttt{Wave44-}\allowbreak\texttt{Simple}) is hard to beat on compact models, while 4-wide parallel waves with early stopping cut solver wall-clock time by \ValWallRatioMin{}--$2.1\times$ relative to sequential Adaptive-\allowbreak Consistency by construction. Conceptually, our separation of Hard Answer Quarantine from Conditional Method Tabu and stall-gated \texttt{PO} directly adapts Glover's Tabu Search~\cite{glover1989tabu} and Mladenovi\'c and Hansen's VNS shaking~\cite{mladenovic1997vns}---alongside de Bono's lateral thinking~\cite{debono1970,debono1972} and our prior position note~\cite{fischetti2026lateral}---to LLM-based reasoning.

\paragraph{LLM-as-a-judge biases.}
Panickssery, Bowman, and Feng~\cite{panickssery2024self} showed that LLM evaluators systematically favor their own generations. Requiring concrete counterexamples before demoting an unrefuted claim, protecting strong mathematical consensus on bounded tasks, and auditing open-conjecture proofs simultaneously with two distinct provider families in fresh contexts directly counteract single-model self-preference and correlated blind spots.

\section{Open-Problem Case Series: 28 Proofs with Lean-Checked Certificates}
\label{sec:discovery}

To test the open-research \texttt{CG-Lateral} protocol (Section~\ref{sec:open_arch}) beyond bounded competition suites, we applied it to concrete open-problem instances drawn from four established mathematical-discovery repositories and classical conjecture catalogues, using frontier Gemini, Claude, and GPT models available to the public as of December~6, 2026. As is customary when attacking a list of long-standing open conjectures, rather than claiming an exhaustive benchmark sweep with a fixed pass rate across an entire library, this section documents a \emph{curated existence case series} of \ValNZenodoTotal{} archived solutions with Lean~4-checked certificates, reporting exact per-instance status, active wall-clock time, audit rounds, and verification scope.

\paragraph{Library provenance and portfolio curation.}
Every parent problem originates from a public mathematical-discovery benchmark or canonical open-problem catalogue (per-instance library tags appear in Table~\ref{tab:app_zenodo28}). While the 13 \emph{Closed} instances settle concrete open instances of problems posed in those sources (which in some cases also state general-$n$ problems), the 15 \emph{Subcase} instances carve out restricted regimes, auxiliary inequalities, or sharpened bounds on broader open conjectures (not every individual restricted subcase carries a separate external reference certifying that specific slice as open):
\begin{itemize}[leftmargin=*, itemsep=2pt]
  \item \textbf{Canonical geometric covering catalogues~\cite{tarnaigaspar1995,melissenschuur1996,nurmelaostergard2000,zong2010hadwiger,yu2023simplices} (\ValNZenodoCoveringLit{} instances, all \emph{Closed}):} long-standing optimal equal-disk covering problems for the unit square ($n=8,9,10$, open for over 30~years), equilateral triangle ($n=7,8$), regular pentagon ($n=6,7$), and regular hexagon ($n=8,9$), together with Chuanming Zong's quantitative Hadwiger simplex-covering program~\cite{zong2010hadwiger,yu2023simplices}.
  \item \textbf{Google DeepMind AlphaEvolve 67-problem repository~\cite{georgiev2025alphaevolve} (\ValNZenodoAlphaEvolve{} instances: 3 \emph{Closed}, 2 \emph{Subcase}):} regular hexagon packings for $n=6,7$ (Problem~\#6.35), primal Smale's mean value conjecture at $d=6$, Szemer\'edi--Trotter point--line incidence lower bounds (Problem~\#6.56), and Rudin polynomials on $\mathbb{S}^d$ (our rejected-\texttt{PO} contrast case on $C_2$ in Section~\ref{sec:case_hadwiger_c2} also comes from this repository).
  \item \textbf{Epoch AI \emph{FrontierMath: Open Problems}~\cite{epoch2026frontiermath} (\ValNZenodoFrontierMath{} \emph{Subcase} instance):} the Earth--Moon biplanar graph coloring problem ($i_3(G) \le 1 \Rightarrow \chi(G) \le 9$ for all $n \ge 1$).
  \item \textbf{Classical open conjectures (\ValNZenodoClassical{} \emph{Subcase} instances):} well-known open problems---several tracked in public repositories such as~\cite{openai2026mathrepo}---covering the Hirsch diameter bound in dimension~4 (recall that the general Hirsch conjecture $\Delta(d,n)\le n-d$, where $\Delta(d,n)$ is the maximum combinatorial diameter of a $d$-polytope with $n$ facets, was disproved by Santos~\cite{santos2012hirsch}, while $d=4$ remains open; here $\Delta(4,13)\le 9$ and $\Delta(4,14)\le 10$), Frankl's union-closed conjecture (height~5 and 3-set $h(D_T)\le 3$; cf.\ Gilmer~\cite{gilmer2022frankl}), Tuza's conjecture ($\Delta(T(G))\le 5$, verified non-subsumed by prior density bounds via a 336-vertex witness), Tutte's 3-flow conjecture (5-edge-cut shores $\le 11$), Seymour's dyadic conjecture ($|S\cap B|\le 5, 7$), the Conforti--Cornu\'ejols conjecture (rank $\le 3, \tau\le 2$), static vacuum Einstein metrics ($\Lambda>0$), the conformally hyperbolic Anti-de Sitter (AdS) Penrose inequality, and dual-site phosphorylation multistability.
\end{itemize}

\paragraph{Scope, selection transparency, and resource accounting.}
We emphasize three important caveats. First, this portfolio is a curated existence case series of \ValNZenodoTotal{} solved instances, not an exhaustive benchmark sweep of AlphaEvolve or FrontierMath, and it does not track a fixed denominator of exploratory problem targets abandoned prior to archiving. For selection transparency, Table~\ref{tab:app_excluded10} in Appendix~\ref{app:zenodo} lists all ten additional Zenodo preprints archived during broader exploratory runs and deliberately excluded here because subsequent checks identified them as independent re-proofs of previously settled cases, limited-scope notes, or regimes with substantial prior-art overlap. Second, while every record passed multi-round cross-family AI auditing and independent Lean~4 kernel checks under the explicit \emph{Full}/\emph{Core}/\emph{Axiom} scope taxonomy of Section~\ref{sec:open_arch} (noting that Record~15's \emph{Full} formalization relies on \texttt{native\_decide}, adding the Lean compiler to its trusted base), none of the \ValNZenodoTotal{} Zenodo preprints have yet undergone external human journal peer review. Third, because these runs executed through provider CLI subscriptions rather than metered per-call API billing, exact per-instance token counts, USD totals, and complete raw discovery transcripts were not logged uniformly across all \ValNZenodoTotal{} records (the verbatim cues quoted in Section~\ref{sec:po_cases} are drawn from the author's session ledgers rather than uniformly archived transcripts inside the Zenodo bundles). Table~\ref{tab:app_zenodo28} therefore reports the observable per-instance telemetry---cumulative active wall-clock hours (summing consecutive artifact-timestamp intervals $\le 1.5$\,h and excluding unattended overnight or inter-session idle gaps $> 1.5$\,h), number of cross-family audit rounds, model families involved (\texttt{G}/\texttt{A}/\texttt{O}), author-logged \texttt{PO} attribution (\texttt{Yes*} vs.\ \texttt{No}, where the asterisk marks an observational session-record attribution rather than a causal proof of necessity), Lean~4 verification scope (\emph{Full}/\emph{Core}/\emph{Axiom}), and public Zenodo Lean~4 theorem counts---while exact token-level cost accounting is carried out in the controlled open-weight study of Section~\ref{sec:ablations}.

Table~\ref{tab:zenodo_domains} summarizes the \ValNZenodoTotal{} curated instances across \ValNZenodoDomains{} mathematical domains, and Appendix~\ref{app:zenodo} (Table~\ref{tab:app_zenodo28}) gives the full per-instance telemetry and resolvable Zenodo DOIs. Three structural patterns stand out: (i)~all \ValNZenodoTotal{} instances carry Lean~4 kernel checks (\ValNZenodoPureLean{} zero-dependency Pure Lean~4.36.0 and 1 Mathlib-based archive; \ValNZenodoLeanFull{} \emph{Full}, \ValNZenodoLeanCore{} \emph{Core}, \ValNZenodoLeanAxiom{} \emph{Axiom}); (ii)~median active wall-clock completion time is \ValZenodoWallMedian{} (ranging from \ValZenodoWallMin{} on primal Smale $d=6$ and 1.7\,h on $n=6$ hexagon packing up to \ValZenodoWallMax{} on Frankl height-5 including its unified v2 revisions); and (iii)~agent-generated \texttt{PO} cues preceded the structural pivot on \ValNZenodoPOStar{}/\ValNZenodoTotal{} instances (35.7\%), whereas direct reasoning paired with cross-family auditing and exact certification carried the load on the remaining \ValNZenodoPONo{}/\ValNZenodoTotal{} instances (64.3\%). Independent verification of every mathematical claim rests on inspecting and executing the corresponding Zenodo package.

\begin{table}[htbp]
\centering
\caption{Domain breakdown of the 28 curated open-problem instances archived on Zenodo under the open-research \texttt{CG-Lateral} protocol (13 fully closed instances, 15 proved subcases/regimes of broader open conjectures; median active wall-clock 3.8\,h excluding unattended idle gaps $>1.5$\,h; \texttt{PO} contributed on 10/28 instances). Full per-instance telemetry and DOIs appear in Table~\ref{tab:app_zenodo28}.}
\label{tab:zenodo_domains}
\resizebox{\textwidth}{!}{%
\begin{tabular}{@{}lcccp{9.6cm}@{}}
\toprule
Mathematical Domain & Instances & Closed / Subcase & \texttt{PO}* & Representative Certified Results \\
\midrule
Covering \& Hadwiger Geom. & 10 & 10 / 0 & 4 & Disk covering (square $n=8,9,10$; triangle $7,8$; pentagon $6,7$; hexagon $8,9$) and exact Hadwiger simplices $\Gamma_{n+3}(S^n)$, $\Gamma_7(S^3)=7/11$ \\
Polyhedral \& Comb.\ Opt. & 5 & 0 / 5 & 0 & Hirsch bounds $\Delta(4,13)\le 9$ and $\Delta(4,14)\le 10$, Seymour dyadic ($\le 5, \le 7$), Conforti--Cornu\'ejols (rank $\le 3$) \\
Extremal Combinatorics & 5 & 0 / 5 & 1 & Frankl height-5 and 3-set $h(D_T)\le 3$, Tuza $\Delta(T(G))\le 5$, Tutte 3-flow (shores $\le 11$), Earth--Moon ($i_3(G)\le 1$) \\
Discrete \& Convex Geometry & 3 & 2 / 1 & 3 & Packing unit regular hexagons ($n=6,7$) and Szemer\'edi--Trotter point--line incidence lower bounds (AlphaEvolve repository) \\
Math.\ Physics \& Biology & 3 & 0 / 3 & 0 & Static vacuum Einstein $\Lambda>0$ (cubic reduction), conformally hyperbolic AdS Penrose ($\Lambda=-3$), dual-site phosphorylation \\
Analysis \& Poly.\ Ineq. & 2 & 1 / 1 & 2 & Primal Smale mean value conjecture at $d=6$ (exact $\mathbb{Q}$-SOS) and Rudin polynomials on $\mathbb{S}^d$ (AlphaEvolve repository) \\
\midrule
\textbf{Total Curated Portfolio} & \textbf{28} & \textbf{13 / 15} & \textbf{10} & All 28 archived with Lean~4 kernel checks (7 Full pure + 1 Full Mathlib, 18 Core, 2 Axiom) \\
\bottomrule
\end{tabular}}
\end{table}

\section{Five Discovery Journeys}
\label{sec:po_cases}

To illustrate how the protocol operates end-to-end on real library instances---initial attack, stall diagnosis, verbatim \texttt{PO} (when used), cross-family referee catches, Lean~4 formalization, and final manuscript---we trace five complete journeys. To keep the exposition accessible to computer-science and optimization readers, we reproduce each journey's focal provocation \emph{verbatim} and describe the proof stages conceptually without heavy symbolic machinery, referring to the linked Zenodo archives for full formal derivations. These journeys are \emph{observational case histories} rather than a randomized frontier ablation. As specified in Section~\ref{sec:gates}, \emph{none of the provocations below were authored by a human}.

\subsection{Journey 1 (Pheromone \texttt{PO}): Disk Coverings of the Unit Square (\texorpdfstring{$n=8,9,10$}{n=8,9,10})}
\label{sec:case_covering}

\paragraph{Problem and initial stall.}
Covering the unit square by $n$ equal disks of minimum radius (and proving uniqueness of the center set up to square symmetries) is a non-convex global optimization problem over discrete contact topologies counting how many disks touch corners, side interiors, or the strict interior (1{,}287 topologies for $n=9$; 3{,}003 for $n=10$, where global optimality of the conjectured 3--4--3 layout from~\cite{tarnaigaspar1995,melissenschuur1996,nurmelaostergard2000} had remained open for over 30~years). Initial Gemini attacks using local sequential linear programming repeatedly stalled at suboptimal radii because freezing Voronoi cell vertices prevented boundary contact points from sliding, while naive spatial branch-and-bound exploded across thousands of topologies.

\paragraph{Pheromone-triggered \texttt{PO} and proof stages.}
On $n=8$~\cite{fischetti2026coversq8} (3.8\,h total wall-clock), solving the 26-contact Karush--Kuhn--Tucker (KKT) optimality linear program at the candidate optimum returned identically zero dual weights on all four corners of the square. The orchestrator lifted that numerical trace anomaly directly into a pheromone \texttt{PO}:
\begin{quote}
\emph{``PO: The 4 corners have zero KKT weight.''}
\end{quote}
That single cue was followed by a clean geometric reduction. Zero KKT weights alone do not justify dropping constraints; instead, the cue prompted checking the corner geometry directly. Because each corner of the square is a right angle, Thales's theorem places the corner on the circle having its two adjacent edge-split points as a diameter; whenever the corner disk's center lies on the inward side of that chord (checked explicitly by a linear half-space inequality), the disk covers both split points and automatically covers the corner, rendering all four corner constraints geometrically redundant. Removing those redundant constraints decoupled the remaining 22 contacts into independent horizontal and vertical contact graphs whose second-order curvature matrices are weighted graph Laplacians anchored to the fixed sides of the square. A simple breadth-first search (BFS) reachability check proved strict local positive definiteness of the incumbent basin, while exact rational interval branch-and-bound ruled out both all competing topologies and any improved configuration outside the certified local neighborhood within the incumbent topology, yielding a certified global optimum. (A companion pheromone cue on equilateral-triangle covering for $n=7$---verbatim \emph{``PO: The equilateral triangle has no $\sqrt{3}$''}---similarly eliminated floating-point radicals via an exact integer Eisenstein lattice.)

\paragraph{Scaling to $n=9,10$, cross-family audits, and Lean~4 lock.}
Extending this geometric-reach reduction to $n=9$ (3.0\,h~\cite{fischetti2026coversq9}, tagged \texttt{Yes*} in Table~\ref{tab:app_zenodo28} for directly carrying over the $n=8$ pheromone pivot) and $n=10$ (3.9\,h~\cite{fischetti2026coversq10}, tagged \texttt{No} because no new \texttt{PO} cue was issued on $n=10$) added two elementary coverage filters at a slightly enlarged cap radius: corner disks cannot span an entire side (forcing at least one strictly edge-interior disk per side), and boundary disks alone cannot reach the center of the square (forcing at least one strictly interior disk). On $n=9$, those two filters eliminated 1{,}286 of 1{,}287 topologies before branching. On $n=10$, they collapsed $3{,}003 \to 45 \to 9$ raw topologies and exactly 3 canonical symmetry classes. Combined with exact rational KKT sum-of-squares refutations of competing basins and pure-integer branch-and-bound (154{,}950 splits, zero open boxes), the $n=10$ package---generated with Gemini and audited across 4 independent rounds by Claude and GPT (hence \texttt{G,A,O} in Table~\ref{tab:app_zenodo28})---compiled into 134 Pure Lean~4.36.0 theorems checked by \texttt{leanchecker}~\cite{fischetti2026coversq10}.

\subsection{Journey 2 (Pure Metaphorical \texttt{PO}): Frankl's Conjecture at Height Five}
\label{sec:case_frankl}

\paragraph{Problem and initial stall.}
Frankl's union-closed sets conjecture asks whether every finite family of sets closed under pairwise union contains an element appearing in at least half of the sets (see Gilmer~\cite{gilmer2022frankl} for the breakthrough constant lower bound). In the height-five regime---where the longest strictly increasing chain of nonempty sets in the family has length~5~\cite{fischetti2026frankl}---initial direct weighting attempts over a hypothetical minimum counterexample repeatedly stalled on the branch where the most frequent elements require at least four independent generators to cover them.

\paragraph{Verbatim \texttt{PO} and translation.}
Inside the open-research workflow's Wave-2 pure-metaphor provocation slot (Regime~2 of Section~\ref{sec:gates}, distinct from the deterministic 12-word SHA-256 pool of Section~\ref{sec:ablations}, with the model selecting a dual-poset lens under protocol v2.2), the agent generated a purely metaphorical de Bono cue containing zero mathematical terminology:
\begin{quote}
\emph{``PO: a parliament where every unanimous coalition automatically doubles the weight of the smallest dissenting minority.''}
\end{quote}
Reading ``unanimous coalition'' as the full ground set and ``dissenting minority'' as the complement of a set, the solver introduced two structural moves that entered the final proof~\cite{fischetti2026frankl}: (i)~\emph{complement inversion}, replacing the union-closed family with its complement family (excluding the empty set, hence closed under nonempty intersections), which collapsed the depth of each element's minimal dissenting cover to at most two steps; and (ii)~\emph{four-separator balance decomposition}, translating the ``doubling'' rule into a weighted linear balance across four separating elements (exact rational weights $1/3$ and $1/2$) that eliminated the four-or-more-generator branch without computer search by checking nonnegativity across 65 disjoint core--defect configurations.

\paragraph{Cross-family auditing, Lean~4 scope, and priority note.}
The provocation alone did not produce an error-free proof. Fresh-context dual auditing across Claude and GPT (3 full manuscript/proof audit rounds) caught four genuine defects missed by single-family review: an off-by-one deletion slip, an unlisted integer ray in a linear-programming subproblem, two faulty miss bounds exposed by orthogonal counterexamples from the two auditing families, and a height-definition boundary slip. As noted in Section~\ref{sec:open_arch}, this early formalization (14 modules, 108 theorems, 279 lemmas, 8{,}974 lines, \texttt{0 sorry}~\cite{fischetti2026frankl}, 15.7\,h active wall-clock including unified v2 revisions) is our sole exception to the Pure Lean~4 rule: it imports Mathlib and uses \texttt{native\_decide} in \texttt{Case2Certificate.lean} for the remaining finite Case-2 check ($5 \le u \le 255$, separate from the computer-free four-generator elimination). We note an earlier October~20, 2026 online manuscript claiming a height-five proof without formal verification~\cite{wesolve2026frankl}. Unlike the ten excluded preprints in Table~\ref{tab:app_excluded10} (which overlap settled journal theorems, peer-cited bounds, or prior public archives without offering a distinct formalization or primary \texttt{PO} journey), we retain Record~15 because~\cite{fischetti2026frankl} provides an independent complement-inversion proof, a self-contained Lean~4 formalization (noting that \texttt{native\_decide} places the Lean compiler in the trusted base), and our clearest pure-metaphor \texttt{PO} case history.

\subsection{Journey 3 (Counter-Claim \texttt{PO}): Packing Unit Regular Hexagons (\texorpdfstring{$n=7 \to n=6$}{n=7 to n=6}, AlphaEvolve \#6.35)}
\label{sec:case_hexagons}

\paragraph{Problem and initial stall.}
Problem~\#6.35 of the AlphaEvolve repository~\cite{georgiev2025alphaevolve} asks for the smallest enclosing regular hexagon that packs $n$ non-overlapping unit regular hexagons (allowing arbitrary rotations). On $n=7$ (3.7\,h wall-clock, 5 audit rounds, 76 Pure Lean~4 theorems~\cite{fischetti2026hex7}), a representation-inversion \texttt{PO} cue (inverting the stalled coordinate search by fixing the central hexagon's orientation and shrinking a rotating container around it, hence tagged \texttt{Yes*} in Table~\ref{tab:app_zenodo28}) preceded a dual reformulation via exact rotational container shrinkage and weighted Voronoi partitions that closed the exact optimum $S(7) = 5/\sqrt{3}$ by exploiting an angular pigeonhole bound over six outer hexagons surrounding a central one. Removing the seventh hexagon for $n=6$, however, destroyed that angular pigeonhole completely, while 100-start continuous optimization stalled above $2.914$ without proving whether $5/\sqrt{3} \approx 2.8868$ remained optimal.

\paragraph{Verbatim counter-claim \texttt{PO} and geometric inversion.}
Rather than repeating continuous search, the orchestrating Gemini agent issued a deliberately provocative \emph{counter-claim} \texttt{PO} asserting that a tighter chiral packing existed:
\begin{quote}
\emph{``PO: 6 unit hexagons DO fit strictly inside $H_{5/\sqrt{3}}$ by tilting 5 outer hexagons in a chiral $C_5$-like ring around an off-center 6th hexagon!''}
\end{quote}
Executing the \emph{Act} step (100 targeted multi-start runs initialized specifically from chiral 5-rings and off-center cores) failed to beat $5/\sqrt{3}$---but the failure exposed \emph{why} no chiral ring can squeeze inside: any two hexagons within $60^\circ$ angular separation below $5/\sqrt{3}$ force one to lie nearly flat near the boundary and the other into a tiny tilted central core (\emph{Core-Trap Lemma}), while any flat outer hexagon near a container corner forces an angular repulsion exceeding $61.5^\circ$ from its neighbors.

\paragraph{Adaptive closure, audits, and Lean~4 lock (1.7\,h total).}
Converting that falsification trace into a dual proof reduced global optimality to a 3D pure-integer interval branch-and-bound over the central core parameters. When a single tight corner micro-box initially failed due to coarse angular rounding, on-demand $1/16^\circ$ endpoint refinement closed all remaining boxes in 24.9\,s of zero-float Python (\texttt{0} open boxes). After 2 independent cross-family audit rounds (Claude and GPT) and compilation of 75 Pure Lean~4.36.0 theorems verified by \texttt{leanchecker}, the full $n=6$ proof and manuscript closed in just 1.7\,h~\cite{fischetti2026hex6}.

\subsection{Journey 4 (Without \texttt{PO}): The Hirsch Bound \texorpdfstring{$\Delta(4,13)\le 9$}{Delta(4,13)<=9}}
\label{sec:case_hirsch}

\paragraph{Initial attack without \texttt{PO}.}
Although the general Hirsch conjecture on polytope diameters was disproved by Santos~\cite{santos2012hirsch}, the four-dimensional case remains open. Our proof that every 4-polytope with 13 facets---and, more generally, the dual facet--ridge graph of every triangulated 3-sphere on 13 vertices---has combinatorial diameter at most 9 (4.4\,h active wall-clock~\cite{fischetti2026hirsch}, followed by the 14-facet bound $\le 10$ in 3.6\,h active~\cite{fischetti2026hirsch14}) used \emph{zero} \texttt{PO} cues. Direct frontier reasoning encoded a BFS-level relaxation as a Boolean satisfiability (SAT) formula split into 8 symmetry orbits and strengthened with level-width cuts, proving unsatisfiability in minutes---initially only for convex 4-polytopes.

\paragraph{Decisive cross-family audit catches and theorem generalization.}
Across 10 independent audit rounds between Claude and GPT, fresh-context cross-family auditing delivered three crucial upgrades:
\begin{enumerate}[leftmargin=*, itemsep=2pt]
  \item \emph{Connectivity fix and topological generalization:} the opposing model family exposed a connectivity flaw via an explicit disconnected counterexample and simultaneously generalized the entire theorem from convex 4-polytopes to \emph{all triangulated 3-spheres} by shifting to the dual graph and proving high connectivity via topological duality (Alexander duality) without requiring convexity.
  \item \emph{Literature and export integrity:} a cross-family auditor flagged that a follow-up target ($\Delta(5,12)=7$) was already settled in Bremner, Deza, Hua, and Schewe~\cite{bremner2013more}, corrected a weak draft lower bound on $\Delta(4,13)$ from 7 to the best known lower bound 8, and independently cross-checked Lean-exported SAT formulas against the Python generator, catching 4{,}368 reordered edge-indicator clauses and a $+420$ count mismatch in reverse unit propagation (RUP) proof additions (16{,}198{,}951 vs.\ 16{,}198{,}531) prior to archiving.
  \item \emph{Clean verification boundary:} certification separates Pure Lean~4.36.0 verification (1{,}530 lines, \texttt{0 sorry}, linking an axiomatic 3-sphere interface to SAT unsatisfiability of the eight $n=13$ orbits) from a standalone Python RUP checker validating 10 binary deletion resolution asymmetric tautology (DRAT) proof traces (the 8 $n=13$ orbits plus 2 small validation cases at $n=8,9$, totaling 16.2~million RUP additions regenerated deterministically via CaDiCaL~\cite{fischetti2026hirsch}). Thus, the topological axioms of the 3-sphere interface (including Alexander duality) and the external Python RUP checker remain outside the Lean~4 kernel trusted base.
\end{enumerate}

\subsection{Journey 5 (Literature Pivot and Rejected-\texttt{PO} Contrast Case): Hadwiger Simplices and \texorpdfstring{$C_2$}{C2}}
\label{sec:case_hadwiger_c2}

\paragraph{Hadwiger simplex coverings (2.3\,h, 216 Pure Lean~4 theorems~\cite{fischetti2026hadwiger}).}
Hadwiger's covering problem asks for the smallest scaling ratio needed to cover an $n$-dimensional simplex by $m$ smaller homothetic copies (part of Zong's quantitative covering program~\cite{zong2010hadwiger}). During our initial Gemini attack, a literature check detected that the starting 3D target (covering the tetrahedron by 6 copies, ratio $2/3$) had already been proved by Yu, Gao, He, and Wu~\cite{yu2023simplices} (published in a non-arXiv journal under ``simplices'' rather than ``tetrahedron''). Rather than archiving a duplicate result, the workflow reused the same linear-programming duality engine to pivot directly to two genuinely open targets from~\cite{yu2023simplices}: (i)~proving an exact closed-form parity formula for covering an $n$-simplex by $n+3$ copies for all $n \ge 3$---recovering $2/3$ in 3D, strictly improving the prior upper bound of~\cite{yu2023simplices} for every $n \ge 4$, and proving uniqueness up to coordinate permutations; and (ii)~closing the prior bracket $[3/5, 11/17]$ for covering the 3D tetrahedron by 7 copies to the exact optimum $7/11$ via two explicit coverings and 160 pure-integer Farkas dual certificates across 29 symmetry orbits. Across 3 cross-family audit rounds (Claude and GPT), the entire pipeline compiled into 216 Pure Lean~4.36.0 theorems checked by \texttt{leanchecker} in 2.3\,h total wall-clock~\cite{fischetti2026hadwiger}.

\paragraph{Contrast case --- rejected \texttt{PO} on the autoconvolution constant $C_2$.}
To show that provocations can also mislead, consider the AlphaEvolve optimization problem seeking the sharp scale-invariant constant $C_2 = \sup_{f \ge 0} \|f * f\|_2^2 / (\|f * f\|_1 \|f * f\|_\infty)$ of the Martin--O'Bryant autoconvolution inequality~\cite{georgiev2025alphaevolve,crmaric2026c2} over nonzero nonnegative functions $f \in L^1(\mathbb{R}) \cap L^2(\mathbb{R})$. A plausible-sounding agent-generated \texttt{PO} urged abandoning spatial functions to work directly on an ``even positive-definite autoconvolution'' assumed to have a real, nonnegative Fourier transform, aiming to prove $C_2 < 1$. Before spending search budget, the Mimic Pre-Filter and Anti-Prover refuted the cue immediately on the unit step function on $[0,1]$, whose self-convolution is supported on $[0,2]$ and has a complex-valued Fourier transform (the cue had conflated \emph{autoconvolution} with \emph{autocorrelation}). Simultaneously, a literature check surfaced Crmari\'c, Kova\v{c}, and Rup\v{c}i\'c~\cite{crmaric2026c2}, proving $C_2 = 1$. Tagging the cue as \texttt{PO\_MISLEADING} aborted the false proof path immediately. Together, these five journeys suggest a plausible operational hypothesis---to be tested via controlled frontier ablations---that \emph{provocations pay off only when paired with a model capable enough to extract valid structure and an adversarial filter capable of rejecting spurious cues}.

\section{Controlled Empirical Ablations on Open-Weight Models}
\label{sec:ablations}

The discovery journeys of Sections~\ref{sec:discovery}--\ref{sec:po_cases} demonstrate what the open-research protocol achieves on frontier models, but they do not causally separate parallel orchestration, verification gating, and static automated \texttt{PO}/Tabu prompts under matched compute. To isolate these components under identical weights, GPU hardware, and Python sandboxes, we conducted a controlled open-weight study comprising \ValNTotal{} nominal-budget evaluations per method (Block~1) and \ValNHardBudgetTotal{} strict matched-cap runs (Block~2), complemented by a bounded \texttt{ArXivMath} diagnostic. Complete per-suite statistics, confidence intervals, and exact tests appear in Appendix~\ref{app:tables}.

\subsection{Experimental Protocol and Bounded AMS-Inspired Baselines}
\label{sec:setup}

All open-weight evaluations ran locally on NVIDIA RTX PRO~6000 Blackwell GPUs (96\,GB VRAM) via \texttt{vLLM} with prefix caching and an isolated Linux Python sandbox (\texttt{sympy}, \texttt{numpy}, \texttt{scipy}; zero network; 15\,s per script). Ground-truth answers and hidden tests are stripped prior to execution, and grading is strictly deterministic and post-hoc.

\paragraph{Block~1 (nominal budget: $80+60+60+80=\ValNTotal{}$ problem--model evaluations per method).}
We evaluated five methods---\texttt{Pass@1}, \texttt{Maj@8}, \texttt{AMS-Adapter}, \texttt{CG-Direct} ($\pi=\text{off}$), and \texttt{CG-Lateral} ($\pi=\text{on}$, protocol v2.2)---across four suites:
\begin{itemize}[leftmargin=*, itemsep=2pt, topsep=3pt]
  \item \textbf{\texttt{MathArena} on \texttt{Qwen3.5-9B} ($N=80$):} 47 \nolinkurl{apex-shortlist} + 33 \nolinkurl{hmmt_feb_2026} (Harvard--MIT Mathematics Tournament~\cite{matharena2026datasets}), development suite prior to code freeze.
  \item \textbf{\texttt{LiveCodeBench v6} on \texttt{Qwen3.5-9B} ($N=60$):} 20 Medium and 40 Hard problems~\cite{jain2025livecodebench}, development suite.
  \item \textbf{\texttt{Confirm60} on \texttt{Qwen3.5-9B} ($N=60$):} 30 \nolinkurl{aime_2026}, 2 \nolinkurl{aime_2026_I}, and 28 \nolinkurl{cmimc_2025}, held out from protocol development. Removing the two near-duplicate \texttt{aime\_2026\_I} transcriptions yields $N=278$ pairs across 198 distinct problems, including $N=218$ pairs across 138 mathematics problems.
  \item \textbf{\texttt{MathArena} on \texttt{Qwen3-32B-FP8} ($N=80$):} post-freeze checkpoint transfer on the same 80 \texttt{MathArena} problems using a larger native FP8 model.
\end{itemize}
On the two \texttt{Qwen3.5-9B} development suites ($N=\ValNFactorial{}$), we additionally ran two ungated 3-solver-per-wave arms (\texttt{Ungated-Direct} and \texttt{Ungated-Lateral}) to form a paired $2\times 2$ architectural comparison. Primary Block~1 inference reports deduplicated problem-clustered sign-flip permutation tests ($100{,}000$ Monte Carlo permutations) with Holm--Bonferroni correction alongside exact McNemar tests on the post-freeze Block~1 slice ($N=140$: \texttt{Confirm60} + checkpoint-transfer \texttt{MathArena-32B}).

\paragraph{Block~2 (strict matched token caps: $1{,}960+300+300=\ValNHardBudgetTotal{}$ runs; \ValNHardBudgetNineB{} on \texttt{Qwen3.5-9B} and \ValNHardBudgetThreeTwoB{} on \texttt{Qwen3-32B-FP8}).}
Because Block~1's nominal 320k pre-call token guard allowed in-flight overshoots (\ValOverCGDir{}/\ValOverCGLat{}/\ValOverAms{}/\ValOverMaj{} overshoots for \texttt{CG-Direct}/\texttt{CG-Lateral}/\texttt{AMS-Adapter}/\texttt{Maj@8}, max \ValMaxTokObserved{}) and included post-hoc grading in wall-clock time, Block~2 enforced pre-request token reservation with dynamic \texttt{max\_tokens} clamping (enforcing \emph{matched token caps} rather than identical \emph{observed token consumption}) and decomposed timing into \texttt{solver\_wall\_s} (excluding post-hoc grading) and cumulative \texttt{LLM API} time (sum of API call durations across parallel workers). Across all \ValNHardBudgetTotal{} tabulated Block~2 evaluations (1{,}960 in Trial~2 plus 600 in Trial~3a/3b, excluding the 280 forced Early-OFF continuations of Trial~1 from this count because the 280 Early-ON outcomes at 320k are shared between Trial~1 and Trial~2), only \ValHardBudgetOvershoots{} micro-overshoot occurred (\texttt{Wave44-Simple} on \texttt{apex\_18} at 160k: 160{,}525 tokens, $+0.33\%$), with zero overshoots across all four 320k passes. Block~2 comprises three sub-studies:
\begin{itemize}[leftmargin=*, itemsep=2pt, topsep=3pt]
  \item \textbf{Pure early-stop isolation:} 140 paired Early-ON vs.\ forced-continuation Early-OFF outcomes per CG variant on \texttt{Qwen3.5-9B}.
  \item \textbf{Matched 160k and 320k equal-cap curves:} $1{,}960$ runs on \texttt{Qwen3.5-9B} across seven arms, adding \texttt{Adaptive-}\allowbreak\texttt{Consistency}~\cite{aggarwal2023adaptive}, verification-free \texttt{Wave44-Simple}, and \texttt{AMS-Wide}.
  \item \textbf{Pre-specified internal prospective test set (\texttt{ConfirmProspective60}):} 30 problems from Brown University Math Olympiad (BRUMO 2025, \nolinkurl{brumo_2025}) and 30 from HMMT November 2025 (\nolinkurl{hmmt_nov_2025}), specified in \nolinkurl{docs/PREREGISTRATION_TRIAL123_2026-12-06.md} (SHA-256 prefix \ValShaPrereg{}, committed in the internal development repository at commits \texttt{2faefbfc} and \texttt{a578228f} on December~6, 2026 prior to Block~2 execution on December~7--8, though potential checkpoint exposure to 2025 contests cannot be ruled out), executed on \emph{both} \texttt{Qwen3.5-9B} (300 runs) and \texttt{Qwen3-32B-FP8} (300 runs; zero overshoots across all 600 runs).
\end{itemize}
Block~2 contrasts use exact two-sided paired McNemar tests with Holm--Bonferroni correction. As recorded in the preregistration document, the pre-specified primary comparisons are \texttt{CG-Direct} versus \{\texttt{Adaptive-Consistency}, \texttt{Wave44-Simple}, \texttt{AMS-Hard}, \texttt{AMS-Wide}\} in Trial~2 and \texttt{CG-Direct} versus \texttt{Adaptive-Consistency} in Trial~3, whereas \texttt{Maj@8} comparisons are exploratory.

\paragraph{Fair-play scope note on AMS.}
The original AMS prover~\cite{lattimer2026ams_blog,lattimer2026ams} runs inside the high-budget \texttt{Shepherd} state-archive runtime on \texttt{gpt-6.1-sol} (scaling on \texttt{ArXivMath} from 4/23 for \texttt{Lone Run 1} and 8/23 for \texttt{Lone Best-of-$k$} to 13/23 for \texttt{Team 4} and 18/23 = 78.3\% for full AMS at 1{,}879 mean turns and \$33.78/problem, with full return to archived states). For local bounded comparisons, \texttt{AMS-Adapter} (termed \texttt{AMS-Hard} under Block~2 hard caps: 1 seed + 1 \texttt{CFVS} call + 2 rollouts + up to two complete and one partial sequential 3-call Proof Team/Verifier cycles within 12 calls) and \texttt{AMS-Wide} (6 exploratory calls + up to two 3-call verification cycles) compress AMS's multi-turn archive loop into a bounded 12-call budget following the public \texttt{prover/} templates~\cite{lattimer2026ams}. Our open-weight benchmarks evaluate these bounded AMS-inspired adapters under matched compact-model caps. They do not contradict AMS's higher-budget frontier curve.

\subsection{Block~1 Nominal-Budget Results and Architectural Decomposition}
\label{sec:res_causal}

\begin{figure}[htbp]
  \centering
  \includegraphics[width=\textwidth]{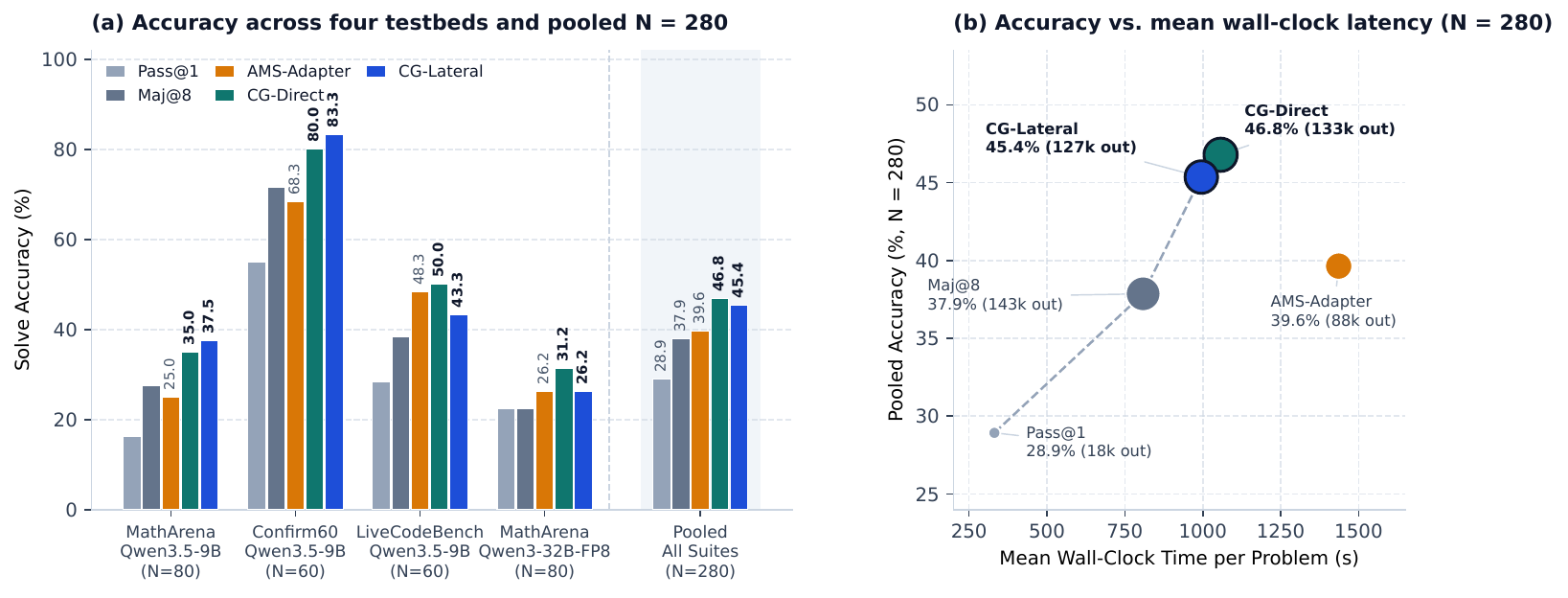}
  \caption{Open-weight nominal-budget benchmark (\ValNTotal{} evaluations per method). \textbf{(a)}~Solve accuracy across all four testbeds and the pooled aggregate. \textbf{(b)}~Accuracy versus mean end-to-end wall-clock latency frontier (bubble area proportional to mean observed output tokens). Relative to \texttt{AMS-Adapter}, both consensus-gated methods achieve higher accuracy and lower mean latency at higher output-token volume; relative to \texttt{Maj@8}, they achieve higher accuracy with fewer output tokens (\ValPoolCGLatTokSaveMaj{}--\ValPoolCGDirTokSaveMaj{}) at longer wall-clock time.}
  \label{fig:glance}
\end{figure}

Table~\ref{tab:headline} and Figure~\ref{fig:glance} report the Block~1 headline solve rates and accuracy--latency frontier. Descriptively across all $N=\ValNTotal{}$ evaluations per method, \texttt{CG-Direct} solves \ValPoolCGDirK{}/\ValNTotal{} (\ValPoolCGDirAcc{}) and \texttt{CG-Lateral} solves \ValPoolCGLatK{}/\ValNTotal{} (\ValPoolCGLatAcc{}), ahead of \texttt{AMS-Adapter} (\ValPoolAmsAcc{}), \texttt{Maj@8} (\ValPoolMajAcc{}), and \texttt{Pass@1} (\ValPoolPassAcc{}), while reducing mean end-to-end wall-clock time by \ValPoolCGLatWallSaveAms{}--\ValPoolCGDirWallSaveAms{} relative to \texttt{AMS-Adapter} at \ValPoolCGLatOutVsAmsAbs{}--\ValPoolCGDirOutVsAmsAbs{} higher observed output-token volume. Under deduplicated problem-clustered inference ($N=278$, Table~\ref{tab:app_mcnemar}), \texttt{CG-Direct} beats both \texttt{AMS-Adapter} (\ValClustCGDirVsAmsPP{}~pp, $p_{\mathrm{Holm}} = \ValClustCGDirVsAmsPHolm{}$) and \texttt{Maj@8} (\ValClustCGDirVsMajPP{}~pp, $p_{\mathrm{Holm}} = \ValClustCGDirVsMajPHolm{}$), whereas \texttt{CG-Lateral} beats \texttt{Maj@8} ($p_{\mathrm{Holm}} = \ValClustCGLatVsMajPHolm{}$) and sits at the Holm boundary against \texttt{AMS-Adapter} ($p = \ValClustCGLatVsAmsP{}$, $p_{\mathrm{Holm}} = \ValClustCGLatVsAmsPHolm{}$). On deduplicated clustered mathematics ($N=218$, 138 distinct problems), \emph{both} \texttt{CG-Direct} and \texttt{CG-Lateral} solve \ValClustMathCGDirK{}/218 (\ValClustMathCGDirAcc{}) versus \ValClustMathAmsK{}/218 (\ValClustMathAmsAcc{}) for \texttt{AMS-Adapter} ($p_{\mathrm{Holm}} \le \ValClustMathCGDirVsAmsPHolm{}$) and \ValClustMathMajK{}/218 (\ValClustMathMajAcc{}) for \texttt{Maj@8} ($p_{\mathrm{Holm}} \le \ValClustMathCGDirVsMajPHolm{}$).

Restricting strictly to the post-freeze Block~1 slice (\texttt{Confirm60} and checkpoint-transfer \texttt{MathArena-32B}, $N=140$, 5-test Holm family; Table~\ref{tab:app_mcnemar}), \texttt{CG-Direct} remains significant against \texttt{Maj@8} ($p = \ValPostFreezeCGDirVsMajP{}$, $p_{\mathrm{Holm}} = 0.0302$), whereas \texttt{CG-Direct} vs.\ \texttt{AMS-Adapter} ($p = \ValPostFreezeCGDirVsAmsP{}$, $p_{\mathrm{Holm}} = 0.0927$), \texttt{CG-Lateral} vs.\ \texttt{Maj@8} ($p = 0.0309$, $p_{\mathrm{Holm}} = 0.0927$), and \texttt{CG-Lateral} vs.\ \texttt{AMS-Adapter} ($p = \ValPostFreezeCGLatVsAmsP{}$, $p_{\mathrm{Holm}} = 0.1078$) do not survive Holm correction.

On the held-out \texttt{Confirm60} problems alone ($N=60$), \texttt{CG-Direct} leads \texttt{Maj@8} by $+8.3$~pp ($p = 0.1797$) and \texttt{AMS-Adapter} by $+11.7$~pp ($p = 0.0923$), while \texttt{CG-Lateral} leads \texttt{AMS-Adapter} by $+15.0$~pp (nominal $p = 0.0490$, $p_{\mathrm{Holm}} = 0.1471$).

\begin{table}[t]
\centering
\caption{Headline solve accuracy across all four testbeds and the pooled evaluation ($N=280$). Bold entries mark the best accuracy in each row. Complete confidence intervals, token counts, latencies, and exact McNemar $p$-values are reported in Appendix~\ref{app:tables}.}
\label{tab:headline}
\resizebox{\textwidth}{!}{%
\begin{tabular}{@{}lrrrrrr@{}}
\toprule
Testbed (Model) & $N$ & \texttt{Pass@1} & \texttt{Maj@8} & \texttt{AMS-Adapter} & \texttt{CG-Direct} & \texttt{CG-Lateral} \\
\midrule
MathArena (\texttt{Qwen3.5-9B}) & 80 & 16.2\% (13/80) & 27.5\% (22/80) & 25.0\% (20/80) & 35.0\% (28/80) & \textbf{37.5\% (30/80)} \\
Confirm60 (\texttt{Qwen3.5-9B}) & 60 & 55.0\% (33/60) & 71.7\% (43/60) & 68.3\% (41/60) & 80.0\% (48/60) & \textbf{83.3\% (50/60)} \\
LiveCodeBench v6 (\texttt{Qwen3.5-9B}) & 60 & 28.3\% (17/60) & 38.3\% (23/60) & 48.3\% (29/60) & \textbf{50.0\% (30/60)} & 43.3\% (26/60) \\
MathArena (\texttt{Qwen3-32B-FP8}) & 80 & 22.5\% (18/80) & 22.5\% (18/80) & 26.2\% (21/80) & \textbf{31.2\% (25/80)} & 26.2\% (21/80) \\
\midrule
Pooled Math (3 suites) & 220 & 29.1\% (64/220) & 37.7\% (83/220) & 37.3\% (82/220) & \textbf{45.9\% (101/220)} & \textbf{45.9\% (101/220)} \\
\textbf{Pooled All Suites} & 280 & 28.9\% (81/280) & 37.9\% (106/280) & 39.6\% (111/280) & \textbf{46.8\% (131/280)} & 45.4\% (127/280) \\
\bottomrule
\end{tabular}}
\end{table}

\begin{figure}[htbp]
  \centering
  \includegraphics[width=\textwidth]{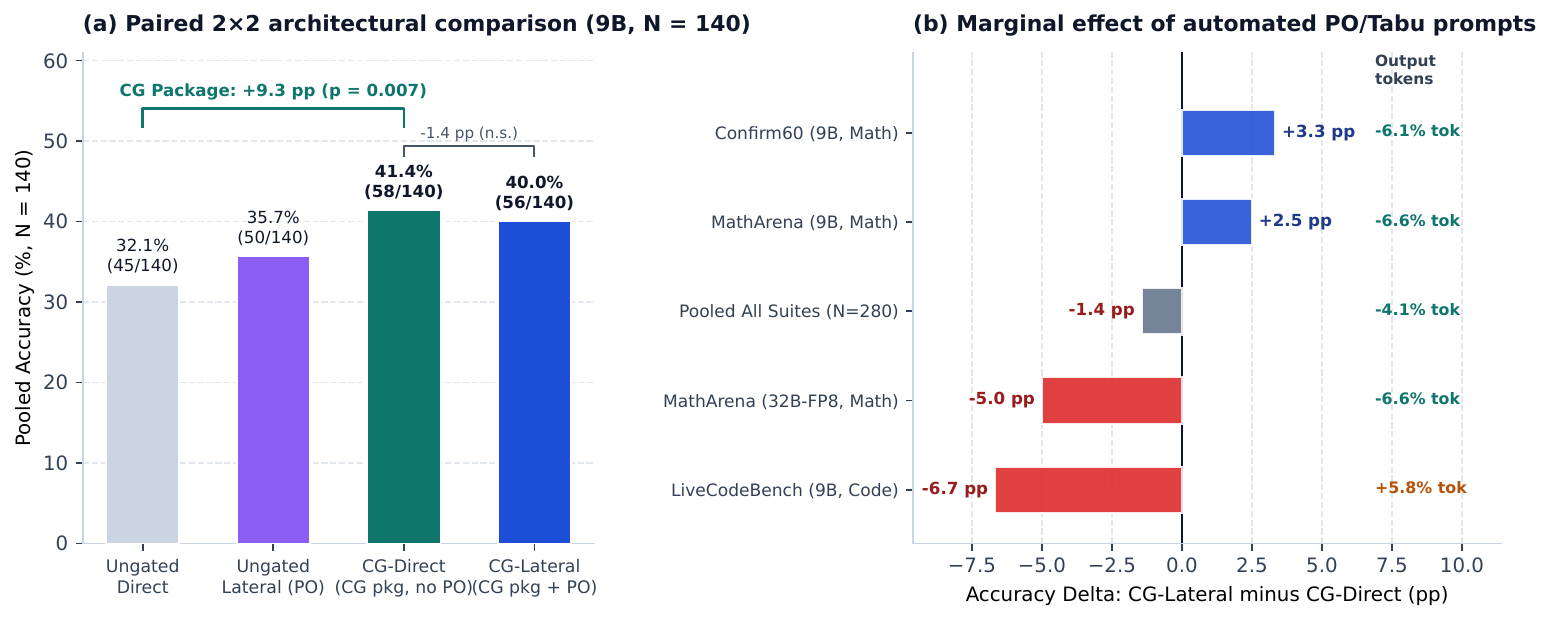}
  \caption{Architectural decomposition on open-weight models. \textbf{(a)}~Paired $2\times 2$ comparison on \texttt{Qwen3.5-9B} ($N=\ValNFactorial{}$): moving from 3-wide \texttt{Ungated-Direct} to 4-wide \texttt{CG-Direct} yields a \ValFactGateLiftPP{}~pp lift ($p_{\mathrm{Holm}} = \ValFactGateLiftPHolm{}$), whereas layering static automated \texttt{PO}/Tabu prompts yields $-1.4$~pp (CI \ValFactCGLatVsCGDirCI{}, $p = \ValFactCGLatVsCGDirP{}$). \textbf{(b)}~Per-suite delta of \texttt{CG-Lateral} minus \texttt{CG-Direct} alongside relative output-token changes ($p \ge 0.289$ across all suites).}
  \label{fig:causal}
\end{figure}

Figure~\ref{fig:causal} isolates static automated \texttt{PO}/Tabu prompts from the broader 4-wide wave architecture on \texttt{Qwen3.5-9B} ($N=\ValNFactorial{}$). Moving from \texttt{Ungated-Direct} (\ValFactUngDirAcc{}, 45/140) to \texttt{CG-Direct} (\ValFactCGDirAcc{}, 58/140)---which jointly changes wave width (4 vs.\ 3 solvers), consensus gating, and arbitration---adds \ValFactGateLiftPP{}~pp ($p = \ValFactGateLiftP{}$, $p_{\mathrm{Holm}} = \ValFactGateLiftPHolm{}$), and moving from \texttt{Ungated-Lateral} (\ValFactUngLatAcc{}) to \texttt{CG-Lateral} (\ValFactCGLatAcc{}) adds \ValFactCGLatVsUngLatPP{}~pp ($p_{\mathrm{Holm}} = \ValFactCGLatVsUngLatPHolm{}$) while cutting critic call share from \ValFactCriticUngPct{} to \ValFactCriticCGPct{}. By contrast, activating the full v2.2 static automated \texttt{PO}/Tabu role-and-prompt package on top of consensus gating (\texttt{CG-Lateral} vs.\ \texttt{CG-Direct}) yields $-1.4$~pp ($-1.43$~pp, 95\% CI \ValFactCGLatVsCGDirCI{}, $p = \ValFactCGLatVsCGDirP{}$; pooled $N=280$: $p = \ValPoolCGLatVsCGDirP{}$), with non-significant per-suite deltas ($p \ge 0.289$, Figure~\ref{fig:causal}b): $+2.5$~pp on \texttt{MathArena-9B}, $+3.3$~pp on \texttt{Confirm60-9B}, $-6.7$~pp on \texttt{LiveCodeBench-9B}, and $-5.0$~pp on \texttt{MathArena-32B} (and in Block~2 prospective math: $-1.7$~pp on 9B vs.\ $+1.7$~pp on 32B). Because the 95\% CI spans up to $\pm 5$--$8$~pp, this null result does not prove exact equivalence. Three non-exclusive factors help explain the null result on compact models:
\begin{itemize}[leftmargin=*, itemsep=2pt, topsep=3pt]
  \item \textbf{Unconditional Wave-1 activation:} Block~1/2 evaluated protocol v2.2 (Appendix~\ref{app:skill}), where \texttt{Blind-PO} runs unconditionally inside Wave~1 without the Stall-Type or Progress/Stall gates recommended in v2.6.
  \item \textbf{Vote dilution on coding:} replacing one of four \texttt{Direct} Wave-1 slots with \texttt{Blind-PO} lowers Wave-1 strong-consensus rates on \texttt{LiveCodeBench} from 30/60 (50.0\%) to 24/60 (40.0\%, sending 7 additional items to Wave~2, matching the $-6.7$~pp coding drop), whereas no monotone 9B$\to$32B size gradient appears across math suites.
  \item \textbf{Post-hoc capability-threshold hypothesis:} consistent with prior evidence that LLMs can be distracted by irrelevant prompt context~\cite{shi2023irrelevant}, converting an abstract or inverted cue into valid mathematical structure (\emph{de Bono movement}) may act as context noise on compact models while aiding escape only above a model-capability threshold. We emphasize that this third explanation was formulated post-hoc and remains an unproved qualitative hypothesis. Testing it rigorously requires measuring a \texttt{PO} $\times$ model-capability interaction under a single fixed stall-gated protocol, yielding the falsifiable prediction that stall-conditioned \texttt{PO} raises Wave-2 rescue rates on frontier models but not on $\le 32\text{B}$ checkpoints.
\end{itemize}

\subsection{Block~2 Matched Hard-Budget Scaling, Prospective Replication, and the False-Consensus Trap}
\label{sec:res_hard_prosp}

Block~2 (\ValNHardBudgetTotal{} matched-cap runs, Figure~\ref{fig:hard_prosp} and Tables~\ref{tab:app_trial1_earlystop}--\ref{tab:app_prospective60}) sharpens four empirical conclusions---including important negative controls against \texttt{Maj@8} and \texttt{Wave44-Simple}:

\begin{figure}[htbp]
  \centering
  \includegraphics[width=\textwidth]{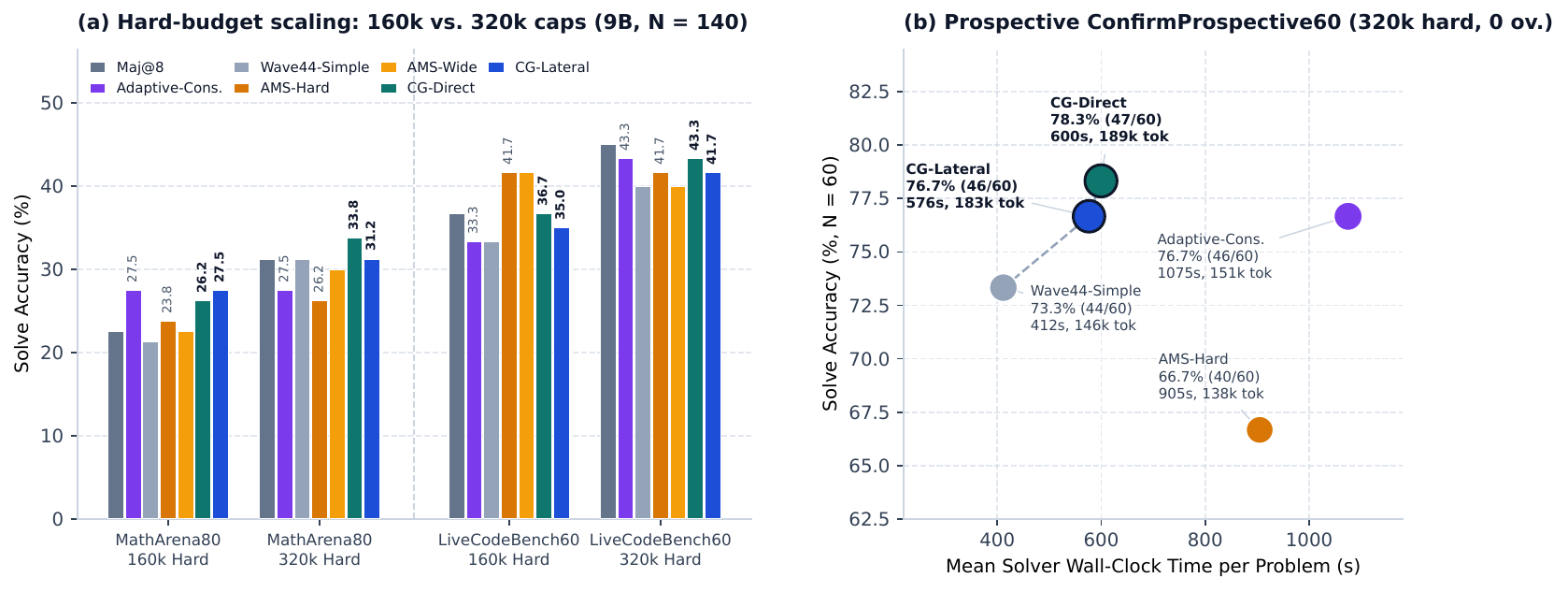}
  \caption{Block~2 strict equal-token hard-budget validation (\ValNHardBudgetTotal{} runs). \textbf{(a)}~Matched 160k and 320k hard-cap accuracy across \texttt{MathArena80} and \texttt{LiveCodeBench60} on \texttt{Qwen3.5-9B} ($1{,}960$ runs). \textbf{(b)}~Pre-specified out-of-sample \texttt{ConfirmProspective60} accuracy versus decomposed solver wall-clock latency on \texttt{Qwen3.5-9B} and \texttt{Qwen3-32B-FP8} (600 runs at 320k cap, zero overshoots).}
  \label{fig:hard_prosp}
\end{figure}

\begin{itemize}[leftmargin=*, itemsep=2pt]
  \item \textbf{Pure early-stop isolation (Table~\ref{tab:app_trial1_earlystop}).} Sharing exact Wave-1 trajectories at 320k ($N=140$, zero overshoots), early stopping cuts observed total tokens by \ValTOneDirPoolTokSave{} (solver wall-clock by \ValTOneDirPoolWallSave{}) for \texttt{CG-Direct} while scoring \ValTOneDirPoolOnK{}/140 (\ValTOneDirPoolOnAcc{}) versus \ValTOneDirPoolOffK{}/140 (\ValTOneDirPoolOffAcc{}, $p = \ValTOneDirPoolP{}$), avoiding \ValTOneDirLcbRegAvoid{} Wave-2 coding regressions. For \texttt{CG-Lateral}, it cuts tokens by \ValTOneLatPoolTokSave{} while scoring 50/140 versus 51/140 ($p = \ValTOneLatPoolP{}$).
  \item \textbf{Matched 160k/320k accuracy versus \texttt{Maj@8} and \texttt{Wave44-Simple} (Figure~\ref{fig:hard_prosp}a, Tables~\ref{tab:app_hard_budget}--\ref{tab:app_trial2_mcnemar}).} Under strict matched token caps on \texttt{Qwen3.5-9B}, \texttt{CG-Direct} finishes numerically first on MathArena80 at 320k (\ValTTwoMathThreeCGDirAcc{}, 808\,s solver wall) ahead of \texttt{Wave44-Simple} (31.2\%, tied second), \texttt{CG-Lateral} (\ValTTwoMathThreeCGLatAcc{}), \texttt{Maj@8} (\ValTTwoMathThreeMajAcc{}), \texttt{AMS-Wide} (\ValTTwoMathThreeAmsWideAcc{}), \texttt{Adaptive-}\allowbreak\texttt{Consistency} (\ValTTwoMathThreeAdaptAcc{}, 1{,}459\,s), and \texttt{AMS-Hard} (\ValTTwoMathThreeAmsHardAcc{}). At 160k on MathArena80, \texttt{CG-Lateral} ties \texttt{Adaptive-}\allowbreak\texttt{Consistency} at the top (\ValTTwoMathOneCGLatAcc{}, while \texttt{CG-Direct} scores 26.2\%) at $2.1\times$ lower solver latency (\ValTTwoMathOneCGLatWall{} vs.\ \ValTTwoMathOneAdaptWall{}). Crucially, however, \emph{Block~2 did not replicate the Block~1 accuracy advantage over \texttt{Maj@8}}: pooled ($N=140$) exact McNemar contrasts (full Trial~2 discordant counts, CIs, and Holm families in Table~\ref{tab:app_trial2_mcnemar}) show no statistically significant separation between \texttt{CG-Direct} and either exploratory \texttt{Maj@8} (160k: \ValTTwoOnePoolCGDirVsMajPP{}~pp, $p = \ValTTwoOnePoolCGDirVsMajP{}$; 320k: \ValTTwoThreePoolCGDirVsMajPP{}~pp, $p = \ValTTwoThreePoolCGDirVsMajP{}$) or the pre-specified primary baseline \texttt{Wave44-Simple} (160k: \ValTTwoOnePoolCGDirVsWavePP{}~pp, $p = \ValTTwoOnePoolCGDirVsWaveP{}$; 320k: \ValTTwoThreePoolCGDirVsWavePP{}~pp, $p = \ValTTwoThreePoolCGDirVsWaveP{}$; $p_{\mathrm{Holm}} = 1.0000$ against \texttt{Wave44-Simple} in every cell, and $p_{\mathrm{Holm}} \ge 0.2812$ across all four primary contrasts in every Trial~2 cell). Notably, at 320k on \texttt{MathArena80} the mean token consumption is nearly unchanged from Block~1 (\texttt{Maj@8}: 198.7k vs.\ 199.6k; \texttt{CG-Direct}: 245.6k vs.\ 234.8k), so the non-replication cannot be attributed to token clamping alone. Rather, Block~2 used fresh random seeds (\texttt{seed\_base} shifted from 20 to 400) and hardened gating, and single-seed run-to-run variance is substantial---for example, \texttt{Maj@8} on \texttt{LiveCodeBench60} moves from 23/60 (38.3\%) in Block~1 to 27/60 (45.0\%, $+6.7$~pp) in Block~2 at comparable token usage. On 160k coding (\texttt{LiveCodeBench60}), both AMS variants edge ahead numerically (\ValTTwoLcbOneAmsHardAcc{} vs.\ \ValTTwoLcbOneCGDirAcc{} for \texttt{CG-Direct}, $p_{\mathrm{Holm}} = \ValTTwoLcbOneCGDirVsAmsHardPHolm{}$), consistent with narrower loops preserving more per-attempt tokens when executable public tests are available.
  \item \textbf{Latency gains come from 4-wide wave parallelism, not fewer total tokens (Figure~\ref{fig:hard_prosp}b, Table~\ref{tab:app_prospective60}).} Across all Block~2 suites (including 160k coding, where the observed ratio is \ValWallRatioMin{}), 4-wide parallel waves with early stopping yield an observed \ValWallRatioMin{}--$2.1\times$ solver wall-clock reduction relative to our sequential \texttt{Adaptive-}\allowbreak\texttt{Consistency} implementation---an architectural speedup that follows by construction from parallelizing 4 workers (and would narrow against a batched-4 variant of \texttt{Adaptive-}\allowbreak\texttt{Consistency}) while consuming comparable or higher cumulative tokens (e.g., on \texttt{ConfirmProspective60} 9B: 188.5k tokens and 1{,}582\,s cumulative LLM API time for \texttt{CG-Direct} vs.\ 150.9k tokens and 1{,}525\,s for \texttt{Adaptive-}\allowbreak\texttt{Consistency}, and 138.1k for \texttt{AMS-Hard}). Conversely, verification-free \texttt{Maj@8} (489/560/376/532\,s vs.\ 548/808/474/737\,s for \texttt{CG-Direct} across the four Table~\ref{tab:app_hard_budget} cells) and \texttt{Wave44-Simple} are consistently faster in wall-clock time because they pay zero LLM verification overhead. On the pre-specified primary prospective contrast (\texttt{ConfirmProspective60}, $N=60$, 320k cap, zero overshoots across all 600 runs), \texttt{CG-Direct} (\ValTThreeCGDirAcc{}, \ValTThreeCGDirWall{}) and \texttt{CG-Lateral} (\ValTThreeCGLatAcc{}, \ValTThreeCGLatWall{}) on 9B show no statistically significant accuracy difference from \texttt{Adaptive-}\allowbreak\texttt{Consistency} (\ValTThreeAdaptAcc{}, 95\% CI \ValTThreeCGDirVsAdaptCI{}, $p = \ValTThreeCGDirVsAdaptP{}$) at \ValTThreeWallRatioAdapt{}--\ValTThreeCGLatWallRatioAdapt{} lower observed wall-clock latency, while on the secondary contrast against \texttt{AMS-Hard} (\ValTThreeAmsHardAcc{}) the nominal lead does not survive Holm correction ($p = \ValTThreeCGDirVsAmsP{}$, $p_{\mathrm{Holm}} = \ValTThreeCGDirVsAmsPHolm{}$). On 32B (Table~\ref{tab:app_prospective60}, Panel~B), \texttt{CG-Lateral} finishes numerically highest at \ValTThreeBCGLatAcc{} (\ValTThreeBCGLatK{}/60, \ValTThreeBCGLatWall{}), followed by \texttt{CG-Direct} (\ValTThreeBCGDirAcc{}, \ValTThreeBCGDirWall{}) and \texttt{AMS-Hard} (\ValTThreeBAmsHardAcc{}, \ValTThreeBAmsHardWall{}), then \texttt{Wave44-}\allowbreak\texttt{Simple} (\ValTThreeBWaveAcc{}, lowest latency at \ValTThreeBWaveWall{}) and \texttt{Adaptive-}\allowbreak\texttt{Consistency} (\ValTThreeBAdaptAcc{}, \ValTThreeBAdaptWall{}), with non-significant pairwise accuracy contrasts versus \texttt{CG-Direct} (primary vs.\ \texttt{Adaptive-}\allowbreak\texttt{Consistency}: $p = 0.3750$; \texttt{CG-Lateral} vs.\ \texttt{Adaptive-}\allowbreak\texttt{Consistency}: $p = \ValTThreeBCGLatVsAdaptP{}$) and \ValTThreeBWallRatioAdapt{}--\ValTThreeBCGLatWallRatioAdapt{} observed wall-clock reduction over sequential \texttt{Adaptive-}\allowbreak\texttt{Consistency}.
  \item \textbf{Boundary diagnostic: the false-consensus early-stop trap on \texttt{ArXivMath}.} To test where bounded consensus gating breaks down on research-level mathematics, we ran bounded trials ($\le 11$ calls) on the 23 \texttt{ArXivMath} problems of~\cite{lattimer2026ams} (Table~\ref{tab:app_frontier_arxiv}). On \nolinkurl{claude-haiku-5-5} and \nolinkurl{claude-sonnet-5-5}, bounded ungated/single-wave arms achieved at most 2/23 solved under the AMS LLM-judge protocol (while local \texttt{ams\_prover} on Sonnet reached 6/23 right answers and 2/23 solved). Evaluating bounded \texttt{CG-Lateral} on \nolinkurl{gpt-6.1-sol} under deterministic locked-answer grading (halted after \ValArxivGptPartialN{} problems at 0/\ValArxivGptPartialN{} right answers, mean cost \ValArxivGptPartialUsd{}, vs.\ high-budget AMS's \ValArxivGptAmsSolved{}/\ValArxivGptPartialN{} LLM-judge-accepted solves at \ValArxivGptAmsUsd{} and \ValArxivGptAmsTurns{} mean turns) revealed that on \ValArxivGptPartialEarly{}/\ValArxivGptPartialN{} problems shallow single-shot solvers converged across parallel draws to the \emph{same wrong answer} and triggered early stopping at five calls (\ValArxivGptStrongEarly{} strong, \ValArxivGptModEarly{} moderate), while the remaining five also failed after Wave~2. Whenever a research problem harbors a deceptive heuristic attractor, shallow agreement acts as a false positive rather than a certificate---directly motivating the open-research design of Section~\ref{sec:open_arch}.
\end{itemize}

\FloatBarrier

\section{Conclusions}
\label{sec:conclusions}

In this paper, we formulated \emph{Consensus-Gated Lateral Prompting} (\texttt{CG-Lateral}), an open black-box protocol for mathematical discovery that separates verification-disciplined multi-agent orchestration from stall-gated lateral provocations (\texttt{PO}).

Evaluated as a curated existence case series across established open-problem repositories (AlphaEvolve, FrontierMath, canonical geometric covering catalogues, and classical open conjectures) on frontier Gemini, Claude, and GPT models available to the public as of December~6, 2026, the open-research protocol produced \ValNZenodoTotal{} publicly archived Zenodo preprints with Lean-checked certificates across \ValNZenodoDomains{} domains (\ValNZenodoClosed{} fully closed open instances and \ValNZenodoSubcase{} proved subcases of broader open conjectures; \ValNZenodoPureLean{} Pure Lean~4.36.0 plus 1 Mathlib-based archive; \ValNZenodoLeanFull{} \emph{Full}, \ValNZenodoLeanCore{} \emph{Core}, and \ValNZenodoLeanAxiom{} \emph{Axiom} verification scopes), with median active wall-clock \ValZenodoWallMedian{} and author-logged \texttt{PO} attributions on \ValNZenodoPOStar{}/\ValNZenodoTotal{} instances. Five end-to-end discovery journeys illustrated how pheromone, pure metaphorical, and counter-claim provocations preceded key reformulations on frontier models, while our without-\texttt{PO} Hirsch journey and rejected-$C_2$ contrast case showed that cross-family adversarial auditing and executable filters remain indispensable. Complementing these frontier journeys, controlled open-weight ablations (\ValNTotal{} non-matched nominal evaluations per method plus \ValNHardBudgetTotal{} strict matched-cap runs) showed that 4-wide wave parallelism cuts solver latency by \ValWallRatioMin{}--$2.1\times$ relative to sequential \texttt{Adaptive-Consistency} (while remaining slower than verification-free \texttt{Maj@8} and \texttt{Wave44-Simple}). However, Block~2 did not replicate the nominal Block~1 lead over \texttt{Maj@8} (post-freeze \texttt{CG-Direct} vs.\ \texttt{Maj@8}: $p_{\mathrm{Holm}} = 0.0302$), primary matched-cap accuracy contrasts versus \texttt{Adaptive-Consistency} and \texttt{Wave44-Simple} were null, and static automated \texttt{PO} templates remained statistically indistinguishable from zero. Taken together, these two regimes suggest a practical takeaway and a testable hypothesis: while parallel wave orchestration and adversarial verification form the reliable backbone across model scales, lateral provocations (\texttt{PO}) are hypothesized to pay off only on models capable enough to convert an abstract or inverted cue constructively into valid mathematical structure, rather than treating it as distracting context noise.

Two main limitations and directions for future work stand out. First, our \ValNZenodoTotal{} frontier proofs and five discovery journeys are observational rather than a randomized frontier $2\times 2$ ablation. Directly testing the qualitative capability-threshold hypothesis---whether stall-gated \texttt{PO} transitions from context noise on compact models to measurable escape lift on frontier models---via a controlled, obstruction-conditioned ablation over a fixed prospective problem suite remains an important next step. Second, tighter integration of interactive formal proof assistants (such as in-turn Lean~4 feedback governed by the Stall-Type Gate) and automated per-instance token telemetry across CLI agent runtimes will sharpen both formalization speed and cost-normalized benchmarking.

\section*{Acknowledgments}
The open-weight computational experiments on \texttt{Qwen3.5-9B} and \texttt{Qwen3-32B-FP8} were executed on the Upscale HPC cluster at the University of Padova.

\section*{AI Contribution Disclosure}
The conceptual formulation of lateral prompting and \texttt{CG-Lateral}, benchmark selection, experimental design, interpretation of mathematical and audit findings, and final scientific accountability belong to the human author. Agentic LLM assistants were used extensively for mathematical exploration, Lean~4 formalization, software implementation, experiment orchestration, statistical aggregation, manuscript drafting, and independent cross-family adversarial verification. All controlled open-weight benchmark tables, figures, and inline numerical entries in this paper are regenerated deterministically via \texttt{paper/build\_paper\_assets.py} from the nine SHA-256 verified raw files documented in Appendix~\ref{app:prompts}, while the \ValNZenodoTotal{}-instance Zenodo portfolio tables are formatted from the manually curated metadata registry embedded in \texttt{paper/build\_paper\_assets.py} (cross-checked against public Zenodo API records; Appendix~\ref{app:zenodo}). All code, skill files, and verified open-weight logs are released at \url{https://github.com/mfischetti-arch/cg-lateral}. Independent full verification of each archived theorem rests on inspecting and executing its corresponding Zenodo package, and the human author takes full responsibility for all content and any remaining errors.


\clearpage
\appendix
\section{Per-Instance Telemetry of the 28 Curated Zenodo Proofs}
\label{app:zenodo}

Table~\ref{tab:app_zenodo28} lists all \ValNZenodoTotal{} curated open-problem instances archived on Zenodo under the open-research \texttt{CG-Lateral} protocol summarized in Section~\ref{sec:discovery}. Every record carries a resolvable DOI (\nolinkurl{10.5281/zenodo.<ID>}) hosting the preprint PDF, exact zero-float verification scripts, and Lean~4 proof artifacts. For selection transparency, Table~\ref{tab:app_excluded10} lists all ten additional exploratory Zenodo preprints excluded from the curated portfolio together with their DOIs and exclusion reasons.

\begin{table}[htbp]
\centering
\caption{Per-instance telemetry for all 28 curated public Zenodo preprints, ordered with fully closed instances first (all DOIs carry the prefix \texttt{10.5281/zenodo.}; v2 revisions appear on Records~12, 15, 17, 27, and~28; ``0-split'' on Records~7--9 denotes zero interval-subdivision splits needed). \emph{Status} distinguishes fully closed open instances (\emph{Closed}: 13, Records~1--13) from complete proofs of challenging open subcases, auxiliary bounds, or sharpened constants on broader conjectures (\emph{Subcase}: 15, Records~14--28). \emph{Active Wall} sums consecutive artifact-timestamp intervals $\le 1.5$\,h per instance, excluding unattended idle gaps $> 1.5$\,h. \emph{Audits (Models)} reports cross-family referee/audit rounds and all frontier model families participating across generation and auditing (G = Google Gemini, A = Anthropic Claude, O = OpenAI GPT; e.g., on Record~3, G led generation while A and O executed the 4 audit rounds). \emph{\texttt{PO}} marks author-logged observational attribution of whether a fresh or directly carried-over agent-generated provocation preceded the key reformulation (\texttt{Yes*}: 10/28, including direct carry-over of the $n=8$ corner-reach pivot on Record~2) or no new provocation was used (\texttt{No}: 18/28, including Record~3). \emph{Scope} states what Lean~4 checks: \emph{Full} = complete discrete/combinatorial statement (7 Pure Lean~4.36.0 records plus Record~15, which imports Mathlib and uses \texttt{native\_decide}), \emph{Core} = finite/algebraic certificate core in Pure Lean~4 without Mathlib $\mathbb{R}$ (18 records; continuous bridge proved in the accompanying manuscript), \emph{Axiom} = axiomatic 3-sphere interface linked to SAT unsatisfiability (2 records). \emph{Thms} reports public compiled Lean~4 theorems matching the Zenodo archives (all 27 records other than Record~15 use zero-dependency Pure Lean~4.36.0, \texttt{0 sorry}, \texttt{leanchecker}-verified; *Record~15 imports Mathlib across 14 modules, 108 theorems, 279 lemmas, 8{,}974 lines, using \texttt{native\_decide} in \texttt{Case2Certificate.lean}; $^{\dagger}$Records~14 and~24 pair Pure Lean~4.36.0 with a standalone Python RUP checker for binary DRAT proofs).}
\label{tab:app_zenodo28}
\resizebox{\textwidth}{!}{%
\begin{tabular}{@{}rlllrrcllrr@{}}
\toprule
\# & Domain & Problem Instance & Library & Status & Active Wall & Audits (Models) & \texttt{PO} & Scope & Thms & Zenodo ID \\
\midrule
1 & Covering \& Hadwiger Geom. & Optimal covering of the unit square by $8$ equal disks & Covering lit. & Closed & 3.8\,h & 4 (G,A,O) & Yes* & Core & 94 & \texttt{24991409} \\
2 & Covering \& Hadwiger Geom. & Optimal covering of the unit square by $9$ equal disks & Covering lit. & Closed & 3.0\,h & 4 (G,A,O) & Yes* & Core & 100 & \texttt{24992239} \\
3 & Covering \& Hadwiger Geom. & Optimal covering of the unit square by $10$ disks (30+ yr open) & Covering lit. & Closed & 3.9\,h & 4 (G,A,O) & No & Core & 134 & \texttt{24997291} \\
4 & Covering \& Hadwiger Geom. & Optimal covering of equilateral triangle by $7$ equal disks & Covering lit. & Closed & 5.3\,h & 5 (G,A,O) & Yes* & Core & 172 & \texttt{24992131} \\
5 & Covering \& Hadwiger Geom. & Optimal covering of equilateral triangle by $8$ equal disks & Covering lit. & Closed & 3.9\,h & 4 (G,A,O) & Yes* & Core & 118 & \texttt{24991495} \\
6 & Covering \& Hadwiger Geom. & Optimal covering of regular pentagon by $6$ equal disks & Covering lit. & Closed & 2.4\,h & 5 (G,A,O) & No & Core & 113 & \texttt{24995645} \\
7 & Covering \& Hadwiger Geom. & Optimal covering of regular pentagon by $7$ equal disks (0-split) & Covering lit. & Closed & 2.6\,h & 4 (G,A,O) & No & Core & 95 & \texttt{24997967} \\
8 & Covering \& Hadwiger Geom. & Optimal covering of regular hexagon by $8$ equal disks (0-split) & Covering lit. & Closed & 2.6\,h & 5 (G,A,O) & No & Core & 91 & \texttt{24996322} \\
9 & Covering \& Hadwiger Geom. & Optimal covering of regular hexagon by $9$ equal disks (0-split) & Covering lit. & Closed & 2.3\,h & 4 (G,A,O) & No & Core & 92 & \texttt{24997086} \\
10 & Covering \& Hadwiger Geom. & Hadwiger simplices $\Gamma_{n+3}(S^n)$ ($n\ge 3$) \& $\Gamma_7(S^3)=7/11$ & Covering lit. & Closed & 2.3\,h & 3 (G,A,O) & No & Core & 216 & \texttt{25008484} \\
11 & Discrete \& Convex Geometry & Packing $n=6$ unit regular hexagons (\#6.35) & AlphaEvolve & Closed & 1.7\,h & 2 (G,A,O) & Yes* & Core & 75 & \texttt{24987716} \\
12 & Discrete \& Convex Geometry & Packing $n=7$ unit regular hexagons (\#6.35, v2) & AlphaEvolve & Closed & 3.7\,h & 5 (G,A,O) & Yes* & Core & 76 & \texttt{24986200} \\
13 & Analysis \& Poly.\ Ineq. & Primal Smale mean value conjecture at $d=6$ ($\mathbb{Q}$-SOS) & AlphaEvolve & Closed & 1.6\,h & 2 (G,A,O) & Yes* & Core & 253 & \texttt{24988335} \\
\midrule
14 & Polyhedral \& Comb.\ Opt. & Hirsch bound $\Delta(4,13)\le 9$ (4-polytopes \& 3-spheres) & Classical & Subcase & 4.4\,h & 10 (A,O) & No & Axiom & 110$^{\dagger}$ & \texttt{24917813} \\
15 & Extremal Combinatorics & Frankl union-closed conjecture at height 5 (v2) & Classical & Subcase & 15.7\,h & 3 (A,O) & Yes* & Full & 108* & \texttt{24956450} \\
16 & Math.\ Physics \& Biology & Static vacuum Einstein $\Lambda > 0$ (cubic horizon-flux bound) & Classical & Subcase & 6.7\,h & 9 (A,O) & No & Core & 40 & \texttt{24922006} \\
17 & Extremal Combinatorics & Tuza's conjecture ($\Delta(T(G))\le 5$, link-block $\le 13$ / cycles, v2) & Classical & Subcase & 10.6\,h & 10 (G,A,O) & No & Full & 64 & \texttt{24974344} \\
18 & Extremal Combinatorics & Tutte's 3-flow conjecture (5-edge-cut shores $\le 11$) & Classical & Subcase & 6.3\,h & 9 (A,O) & No & Full & 95 & \texttt{24928913} \\
19 & Polyhedral \& Comb.\ Opt. & Seymour's dyadic conjecture ($|S\cap B|\le 5$) & Classical & Subcase & 3.7\,h & 7 (A,O) & No & Full & 50 & \texttt{24932330} \\
20 & Math.\ Physics \& Biology & Conformally hyperbolic AdS Penrose ($C^1$ trace threshold) & Classical & Subcase & 4.4\,h & 10 (A,O) & No & Core & 39 & \texttt{24945423} \\
21 & Polyhedral \& Comb.\ Opt. & Seymour's dyadic conjecture ($|S\cap B|\le 7$, rank $\le 7$) & Classical & Subcase & 2.1\,h & 5 (A,O) & No & Full & 85 & \texttt{24956990} \\
22 & Extremal Combinatorics & Frankl conjecture (3-set $T$ with $h(D_T)\le 3$, unbounded $h^*$) & Classical & Subcase & 3.2\,h & 6 (G,A,O) & No & Full & 58 & \texttt{24961207} \\
23 & Polyhedral \& Comb.\ Opt. & Conforti--Cornu\'ejols (rank $\le 3, \tau\le 2$, star-MFMC, 2-sum) & Classical & Subcase & 5.9\,h & 6 (G,A,O) & No & Full & 92 & \texttt{24968574} \\
24 & Polyhedral \& Comb.\ Opt. & Hirsch bound $\Delta(4,14)\le 10$ (4-polytopes \& 3-spheres) & Classical & Subcase & 3.6\,h & 6 (G,A,O) & No & Axiom & 171$^{\dagger}$ & \texttt{24970388} \\
25 & Math.\ Physics \& Biology & Dual-site phosphorylation unbounded multistability & Classical & Subcase & 7.1\,h & 8 (G,A,O) & No & Core & 74 & \texttt{24972589} \\
26 & Extremal Combinatorics & Earth--Moon biplanar graphs ($i_3(G)\le 1 \Rightarrow \chi(G)\le 9$) & FrontierMath & Subcase & 3.8\,h & 10 (G,A,O) & No & Full & 103 & \texttt{24973798} \\
27 & Discrete \& Convex Geometry & Szemer\'edi--Trotter incidence lower-bound constant (\#6.56, v2) & AlphaEvolve & Subcase & 4.8\,h & 7 (G,A,O) & Yes* & Core & 80 & \texttt{24985483} \\
28 & Analysis \& Poly.\ Ineq. & Rudin polynomials on $\mathbb{S}^d$ (low-degree bounds, v2) & AlphaEvolve & Subcase & 5.9\,h & 8 (G,A,O) & Yes* & Core & 129 & \texttt{24985988} \\
\bottomrule
\end{tabular}}
\end{table}

\begin{table}[htbp]
\centering
\caption{Ten additional Zenodo preprints archived during broader exploratory runs and deliberately excluded from the 28-instance curated portfolio (Section~\ref{sec:discovery}), listed for selection transparency (all DOIs carry the prefix \texttt{10.5281/zenodo.}).}
\label{tab:app_excluded10}
\resizebox{\textwidth}{!}{%
\begin{tabular}{@{}rllll@{}}
\toprule
\# & Problem / Preprint Topic & Library & Zenodo ID & Exclusion Reason \\
\midrule
1 & CRNT global attractor ($n=4$, 3+3 linkage, 29{,}700 nets) & Classical & \texttt{24946424} & Prior-art overlap (weakly reversible persistence) \\
2 & CRNT global attractor ($n=4$, 4+2 linkage, 43{,}770 nets) & Classical & \texttt{24953394} & Prior-art overlap (weakly reversible persistence) \\
3 & CRNT global attractor ($n=4$, (3,2,2) linkage, 425{,}355 nets) & Classical & \texttt{24960912} & Prior-art overlap (weakly reversible persistence) \\
4 & Metric TSP $4/3$ gap (half-integral $\le n+10$ edges, v3) & Classical & \texttt{24971816} & Prior-art overlap with adjacent public preprint \\
5 & Benguria--Loss ovals projection-averaging constant & AlphaEvolve & \texttt{24985240} & Prior-art overlap (November 2026 preprint) \\
6 & Erd\H{o}s problem \#324 (polynomial Sidon, limited regime) & FrontierMath & \texttt{24985373} & Limited-scope note (partial regime only) \\
7 & Sphere volume $C(10)$ upper-bound certification (v2) & AlphaEvolve & \texttt{24986316} & Independent re-proof of known bound; no Lean 4 \\
8 & 3D moving sofa conditional upper-bound proof (v2) & AlphaEvolve & \texttt{24986450} & Conditional / superseded bound; no Lean 4 \\
9 & Primal Smale mean value conjecture at $d=5$ ($\mathbb{Q}$-SOS) & AlphaEvolve & \texttt{24987885} & Independent re-proof of settled $d=5$ case \\
10 & Optimal covering of the unit square by $6$ equal disks & Covering lit. & \texttt{24989362} & Independent re-proof of settled case (2019) \\
\bottomrule
\end{tabular}}
\end{table}

\clearpage
\section{Complete Open-Weight Computational Tables and Statistical Tests}
\label{app:tables}

This appendix provides the complete numerical backing for Section~\ref{sec:ablations}. Table~\ref{tab:app_full280} reports Block~1 solve counts, 95\% Wilson confidence intervals, mean role invocations, output and total tokens, and mean end-to-end wall-clock runtimes across all four testbeds and pooled aggregates. Table~\ref{tab:app_mcnemar} presents the problem-clustered sign-flip permutation tests ($N = 278$ / 198 distinct problems; math $N = 218$ / 138 distinct problems), exact two-sided McNemar tests on the post-freeze Block~1 slice ($N=140$: \texttt{Confirm60} + checkpoint-transfer \texttt{MathArena-32B}), and pooled/factorial/per-suite contrasts. Table~\ref{tab:app_factorial_splits} details the paired $2\times 2$ architectural comparison ($N = 140$) and sub-benchmark/difficulty stratifications. Table~\ref{tab:app_frontier_arxiv} summarizes the bounded \texttt{ArXivMath} diagnostic trials alongside the published higher-budget AMS cost curve. Tables~\ref{tab:app_trial1_earlystop}, \ref{tab:app_hard_budget}, \ref{tab:app_trial2_mcnemar}, and~\ref{tab:app_prospective60} report the complete Block~2 matched-cap results (\ValNHardBudgetTotal{} tabulated evaluations: \ValNHardBudgetNineB{} on \texttt{Qwen3.5-9B} and \ValNHardBudgetThreeTwoB{} on \texttt{Qwen3-32B-FP8}): pure early-stop isolation, matched 160k and 320k curves, the complete Trial~2 exact McNemar and Holm--Bonferroni matrix across all four pre-specified primary contrasts plus exploratory \texttt{Maj@8}, and the pre-specified prospective \texttt{ConfirmProspective60} evaluation on both checkpoints.

\begin{table}[htbp]
\centering
\caption{Complete computational results across all four testbeds and pooled aggregates, including 95\% Wilson confidence intervals, mean LLM calls, mean output and total tokens (in thousands), and mean wall-clock time per problem (in seconds).}
\label{tab:app_full280}
\resizebox{\textwidth}{!}{%
\begin{tabular}{@{}llrrrrrr@{}}
\toprule
Suite & Method & Solved & Acc. (95\% CI) & Calls & Out (k) & Tot (k) & Wall (s) \\
\midrule
MathArena (9B, $N=80$) & \texttt{Pass@1} & 13/80 & 16.25\% [9.7, 25.8] & 1.00 & 18.2 & 24.2 & 249 \\
 & \texttt{Maj@8} & 22/80 & 27.50\% [18.9, 38.1] & 8.00 & 147.2 & 198.7 & 562 \\
 & \texttt{AMS-Adapter} & 20/80 & 25.00\% [16.8, 35.5] & 5.61 & 87.4 & 135.4 & 999 \\
 & \texttt{CG-Direct} & 28/80 & 35.00\% [25.5, 45.9] & 9.03 & 154.7 & 245.6 & 910 \\
 & \texttt{CG-Lateral} & 30/80 & 37.50\% [27.7, 48.5] & 8.62 & 144.5 & 226.5 & 797 \\
\midrule
Confirm60 (9B, $N=60$) & \texttt{Pass@1} & 33/60 & 55.00\% [42.5, 66.9] & 1.00 & 16.7 & 22.8 & 234 \\
 & \texttt{Maj@8} & 43/60 & 71.67\% [59.2, 81.5] & 8.00 & 141.0 & 190.9 & 537 \\
 & \texttt{AMS-Adapter} & 41/60 & 68.33\% [55.8, 78.7] & 6.30 & 81.9 & 133.0 & 944 \\
 & \texttt{CG-Direct} & 48/60 & 80.00\% [68.2, 88.2] & 7.68 & 115.5 & 187.8 & 631 \\
 & \texttt{CG-Lateral} & 50/60 & 83.33\% [72.0, 90.7] & 7.33 & 108.4 & 185.9 & 593 \\
\midrule
LiveCodeBench (9B, $N=60$) & \texttt{Pass@1} & 17/60 & 28.33\% [18.5, 40.8] & 1.00 & 15.4 & 25.2 & 206 \\
 & \texttt{Maj@8} & 23/60 & 38.33\% [27.1, 51.0] & 8.00 & 128.4 & 219.5 & 553 \\
 & \texttt{AMS-Adapter} & 29/60 & 48.33\% [36.2, 60.7] & 6.60 & 82.2 & 175.1 & 1003 \\
 & \texttt{CG-Direct} & 30/60 & 50.00\% [37.7, 62.3] & 7.33 & 120.3 & 222.6 & 785 \\
 & \texttt{CG-Lateral} & 26/60 & 43.33\% [31.6, 55.9] & 7.85 & 127.3 & 239.5 & 784 \\
\midrule
MathArena (32B, $N=80$) & \texttt{Pass@1} & 18/80 & 22.50\% [14.7, 32.8] & 1.00 & 19.3 & 21.9 & 581 \\
 & \texttt{Maj@8} & 18/80 & 22.50\% [14.7, 32.8] & 8.00 & 151.2 & 175.9 & 1451 \\
 & \texttt{AMS-Adapter} & 21/80 & 26.25\% [17.9, 36.8] & 7.86 & 98.3 & 116.4 & 2567 \\
 & \texttt{CG-Direct} & 25/80 & 31.25\% [22.2, 42.1] & 8.15 & 132.4 & 156.1 & 1729 \\
 & \texttt{CG-Lateral} & 21/80 & 26.25\% [17.9, 36.8] & 8.41 & 123.6 & 148.6 & 1654 \\
\midrule
Pooled Math ($N=220$) & \texttt{Pass@1} & 64/220 & 29.09\% [23.5, 35.4] & 1.00 & 18.2 & 22.9 & 366 \\
 & \texttt{Maj@8} & 83/220 & 37.73\% [31.6, 44.3] & 8.00 & 147.0 & 188.3 & 878 \\
 & \texttt{AMS-Adapter} & 82/220 & 37.27\% [31.2, 43.8] & 6.62 & 89.9 & 127.8 & 1554 \\
 & \texttt{CG-Direct} & 101/220 & 45.91\% [39.5, 52.5] & 8.34 & 135.9 & 197.3 & 1132 \\
 & \texttt{CG-Lateral} & 101/220 & 45.91\% [39.5, 52.5] & 8.20 & 127.1 & 187.1 & 1053 \\
\midrule
Pooled All ($N=280$) & \texttt{Pass@1} & 81/280 & 28.93\% [23.9, 34.5] & 1.00 & 17.6 & 23.4 & 331 \\
 & \texttt{Maj@8} & 106/280 & 37.86\% [32.4, 43.7] & 8.00 & 143.0 & 195.0 & 809 \\
 & \texttt{AMS-Adapter} & 111/280 & 39.64\% [34.1, 45.5] & 6.61 & 88.2 & 137.9 & 1436 \\
 & \texttt{CG-Direct} & 131/280 & 46.79\% [41.0, 52.6] & 8.12 & 132.6 & 202.7 & 1057 \\
 & \texttt{CG-Lateral} & 127/280 & 45.36\% [39.6, 51.2] & 8.12 & 127.1 & 198.3 & 995 \\
\bottomrule
\end{tabular}}
\end{table}

\begin{table}[htbp]
\centering
\caption{Complete statistical inference matrix with 95\% paired bootstrap confidence intervals (20{,}000 draws; problem-level bootstrap for clustered rows). Top two blocks report deduplicated problem-clustered sign-flip permutation tests (100{,}000 Monte Carlo permutations; minimum observable floor $10^{-5}$), dropping the two near-duplicate AIME items and clustering the 80 MathArena problems across checkpoints ($N=278$ / 198 distinct problems; math $N=218$ / 138 distinct problems). Remaining blocks report exact two-sided McNemar tests, including the post-freeze Block~1 slice (Confirm60 + checkpoint-transfer MathArena-32B, $N=140$). Holm--Bonferroni ($p_{\text{Holm}}$) adjusts within each comparison family.}
\label{tab:app_mcnemar}
\resizebox{\textwidth}{!}{%
\begin{tabular}{@{}lllrrrrr@{}}
\toprule
Scope ($N$) & Method A & Method B & Discordant / Net & $\Delta$ (pp) & 95\% CI (pp) & $p$-value & $p_{\text{Holm}}$ \\
\midrule
Primary Clustered (278 / 198 prob.) & \texttt{CG-Direct} & \texttt{Pass@1} & net +50 (58 cl.) & +17.99 & [+12.9, +23.2] & $\le 10^{-5}$ & $4.00\times 10^{-5}$ \\
 & \texttt{CG-Direct} & \texttt{Maj@8} & net +25 (39 cl.) & +8.99 & [+4.5, +13.7] & 0.0003 & 0.0008 \\
 & \texttt{CG-Direct} & \texttt{AMS-Adapter} & net +20 (45 cl.) & +7.19 & [+2.5, +11.9] & 0.0054 & 0.0108 \\
 & \texttt{CG-Direct} & \texttt{CG-Lateral} & net +4 (35 cl.) & +1.44 & [-2.9, +5.8] & 0.6265 & 0.6265 \\
 & \texttt{CG-Lateral} & \texttt{Pass@1} & net +46 (52 cl.) & +16.55 & [+12.1, +21.2] & $\le 10^{-5}$ & $4.00\times 10^{-5}$ \\
 & \texttt{CG-Lateral} & \texttt{Maj@8} & net +21 (38 cl.) & +7.55 & [+3.3, +12.0] & 0.0014 & 0.0042 \\
 & \texttt{CG-Lateral} & \texttt{AMS-Adapter} & net +16 (46 cl.) & +5.76 & [+1.1, +10.5] & 0.0261 & 0.0521 \\
 & \texttt{CG-Lateral} & \texttt{CG-Direct} & net -4 (35 cl.) & -1.44 & [-5.8, +2.9] & 0.6265 & 0.6265 \\
\midrule
Clustered Math (218 / 138 prob.) & \texttt{CG-Direct} & \texttt{Pass@1} & net +37 (43 cl.) & +16.97 & [+11.4, +22.8] & $\le 10^{-5}$ & $4.00\times 10^{-5}$ \\
 & \texttt{CG-Direct} & \texttt{Maj@8} & net +18 (28 cl.) & +8.26 & [+3.3, +13.4] & 0.0025 & 0.0076 \\
 & \texttt{CG-Direct} & \texttt{AMS-Adapter} & net +19 (36 cl.) & +8.72 & [+3.3, +14.4] & 0.0035 & 0.0076 \\
 & \texttt{CG-Direct} & \texttt{CG-Lateral} & net +0 (25 cl.) & +0.00 & [-4.8, +4.7] & 1.0000 & 1.0000 \\
 & \texttt{CG-Lateral} & \texttt{Pass@1} & net +37 (41 cl.) & +16.97 & [+12.0, +22.3] & $\le 10^{-5}$ & $4.00\times 10^{-5}$ \\
 & \texttt{CG-Lateral} & \texttt{Maj@8} & net +18 (25 cl.) & +8.26 & [+3.8, +12.9] & 0.0010 & 0.0029 \\
 & \texttt{CG-Lateral} & \texttt{AMS-Adapter} & net +19 (37 cl.) & +8.72 & [+3.5, +14.2] & 0.0026 & 0.0053 \\
 & \texttt{CG-Lateral} & \texttt{CG-Direct} & net +0 (25 cl.) & +0.00 & [-4.7, +4.8] & 1.0000 & 1.0000 \\
\midrule
Post-Freeze Block 1 (140: C60+M32B) & \texttt{CG-Direct} & \texttt{Pass@1} & +26/-4 & +15.71 & [+8.6, +22.9] & $5.95\times 10^{-5}$ & 0.0003 \\
 & \texttt{CG-Direct} & \texttt{Maj@8} & +15/-3 & +8.57 & [+2.9, +14.3] & 0.0075 & 0.0302 \\
 & \texttt{CG-Direct} & \texttt{AMS-Adapter} & +17/-6 & +7.86 & [+1.4, +14.3] & 0.0347 & 0.0927 \\
 & \texttt{CG-Lateral} & \texttt{Maj@8} & +14/-4 & +7.14 & [+1.4, +12.9] & 0.0309 & 0.0927 \\
 & \texttt{CG-Lateral} & \texttt{AMS-Adapter} & +17/-8 & +6.43 & [+0.0, +13.6] & 0.1078 & 0.1078 \\
\midrule
Post-Freeze Dedup (138: C58+M32B) & \texttt{CG-Direct} & \texttt{Pass@1} & +26/-4 & +15.94 & [+8.7, +23.2] & $5.95\times 10^{-5}$ & 0.0003 \\
 & \texttt{CG-Direct} & \texttt{Maj@8} & +15/-3 & +8.70 & [+2.9, +14.5] & 0.0075 & 0.0302 \\
 & \texttt{CG-Direct} & \texttt{AMS-Adapter} & +17/-6 & +7.97 & [+1.4, +14.5] & 0.0347 & 0.0927 \\
 & \texttt{CG-Lateral} & \texttt{Maj@8} & +14/-4 & +7.25 & [+1.4, +13.0] & 0.0309 & 0.0927 \\
 & \texttt{CG-Lateral} & \texttt{AMS-Adapter} & +17/-8 & +6.52 & [+0.0, +13.8] & 0.1078 & 0.1078 \\
\midrule
Unclustered Pooled All (280) & \texttt{CG-Direct} & \texttt{Pass@1} & +56/-6 & +17.86 & [+12.9, +22.9] & $2.97\times 10^{-11}$ & $1.19\times 10^{-10}$ \\
 & \texttt{CG-Direct} & \texttt{Maj@8} & +33/-8 & +8.93 & [+4.6, +13.2] & 0.0001 & 0.0003 \\
 & \texttt{CG-Direct} & \texttt{AMS-Adapter} & +33/-13 & +7.14 & [+2.5, +11.8] & 0.0045 & 0.0091 \\
 & \texttt{CG-Direct} & \texttt{CG-Lateral} & +21/-17 & +1.43 & [-2.9, +5.7] & 0.6271 & 0.6271 \\
\midrule
Unclustered Pooled All (280) & \texttt{CG-Lateral} & \texttt{Pass@1} & +50/-4 & +16.43 & [+11.8, +21.4] & $3.80\times 10^{-11}$ & $1.52\times 10^{-10}$ \\
 & \texttt{CG-Lateral} & \texttt{Maj@8} & +31/-10 & +7.50 & [+3.2, +11.8] & 0.0015 & 0.0044 \\
 & \texttt{CG-Lateral} & \texttt{AMS-Adapter} & +33/-17 & +5.71 & [+0.7, +10.7] & 0.0328 & 0.0657 \\
 & \texttt{CG-Lateral} & \texttt{CG-Direct} & +17/-21 & -1.43 & [-5.7, +2.9] & 0.6271 & 0.6271 \\
\midrule
Math 9B (140) & \texttt{CG-Direct} & \texttt{Pass@1} & +32/-2 & +21.43 & [+14.3, +28.6] & $6.94\times 10^{-8}$ & $2.78\times 10^{-7}$ \\
 & \texttt{CG-Direct} & \texttt{Maj@8} & +16/-5 & +7.86 & [+1.4, +14.3] & 0.0266 & 0.0532 \\
 & \texttt{CG-Direct} & \texttt{AMS-Adapter} & +21/-6 & +10.71 & [+3.6, +17.9] & 0.0059 & 0.0178 \\
 & \texttt{CG-Direct} & \texttt{CG-Lateral} & +8/-12 & -2.86 & [-9.3, +3.6] & 0.5034 & 0.5034 \\
\midrule
Math 9B (140) & \texttt{CG-Lateral} & \texttt{Pass@1} & +35/-1 & +24.29 & [+17.1, +32.1] & $1.08\times 10^{-9}$ & $4.31\times 10^{-9}$ \\
 & \texttt{CG-Lateral} & \texttt{Maj@8} & +19/-4 & +10.71 & [+4.3, +17.1] & 0.0026 & 0.0052 \\
 & \texttt{CG-Lateral} & \texttt{AMS-Adapter} & +26/-7 & +13.57 & [+5.7, +21.4] & 0.0013 & 0.0040 \\
 & \texttt{CG-Lateral} & \texttt{CG-Direct} & +12/-8 & +2.86 & [-3.6, +9.3] & 0.5034 & 0.5034 \\
\midrule
Factorial 9B (140, 4 simple effects) & \texttt{CG-Direct} & \texttt{Ungated-Direct} & +17/-4 & +9.29 & [+3.6, +15.7] & 0.0072 & 0.0288 \\
 & \texttt{CG-Lateral} & \texttt{Ungated-Lateral} & +15/-9 & +4.29 & [-2.1, +11.4] & 0.3075 & 0.9224 \\
 & \texttt{Ungated-Lateral} & \texttt{Ungated-Direct} & +11/-6 & +3.57 & [-2.1, +9.3] & 0.3323 & 0.9224 \\
 & \texttt{CG-Lateral} & \texttt{CG-Direct} & +10/-12 & -1.43 & [-7.9, +5.0] & 0.8318 & 0.9224 \\
\midrule
Exploratory: MathArena 9B (80) & \texttt{CG-Lateral} & \texttt{AMS-Adapter} & +13/-3 & +12.50 & [+3.8, +22.5] & 0.0213 & -- \\
 & \texttt{CG-Lateral} & \texttt{CG-Direct} & +7/-5 & +2.50 & [-6.2, +11.2] & 0.7744 & -- \\
Exploratory: Confirm60 (60) & \texttt{CG-Direct} & \texttt{Maj@8} & +7/-2 & +8.33 & [+0.0, +18.3] & 0.1797 & -- \\
 & \texttt{CG-Direct} & \texttt{AMS-Adapter} & +10/-3 & +11.67 & [+0.0, +23.3] & 0.0923 & -- \\
 & \texttt{CG-Lateral} & \texttt{AMS-Adapter} & +13/-4 & +15.00 & [+1.7, +28.3] & 0.0490 & 0.1471 \\
 & \texttt{CG-Lateral} & \texttt{CG-Direct} & +5/-3 & +3.33 & [-5.0, +13.3] & 0.7266 & 0.7266 \\
Exploratory: Confirm58 dedup (58) & \texttt{CG-Lateral} & \texttt{AMS-Adapter} & +13/-4 & +15.52 & [+1.7, +29.3] & 0.0490 & 0.1471 \\
Exploratory: LCB v6 9B (60) & \texttt{CG-Direct} & \texttt{AMS-Adapter} & +5/-4 & +1.67 & [-8.3, +11.7] & 1.0000 & -- \\
 & \texttt{CG-Lateral} & \texttt{CG-Direct} & +3/-7 & -6.67 & [-16.7, +3.3] & 0.3438 & -- \\
Exploratory: MathArena 32B (80) & \texttt{CG-Direct} & \texttt{AMS-Adapter} & +7/-3 & +5.00 & [-2.5, +12.5] & 0.3438 & -- \\
 & \texttt{CG-Lateral} & \texttt{CG-Direct} & +2/-6 & -5.00 & [-12.5, +1.2] & 0.2891 & -- \\
\bottomrule
\end{tabular}}
\end{table}

\begin{table}[htbp]
\centering
\caption{Paired $2\times 2$ architectural factorial (\texttt{Qwen3.5-9B}, $N=140$: MathArena $N=80$ + LiveCodeBench $N=60$) and sub-benchmark/outcome stratifications across all suites. Note that Confirm60 AIME comprises 30 \texttt{aime\_2026} plus 2 near-duplicate \texttt{aime\_2026\_I} items (deduplicated Confirm58 yields 49/58 for \texttt{CG-Lateral} vs.\ 40/58 for \texttt{AMS-Adapter}).}
\label{tab:app_factorial_splits}
\resizebox{\textwidth}{!}{%
\begin{tabular}{@{}lrrrrrrr@{}}
\toprule
Slice ($N$) & \texttt{Pass@1} & \texttt{Maj@8} & \texttt{AMS} & \texttt{Ung-Dir} & \texttt{Ung-Lat} & \texttt{CG-Dir} & \texttt{CG-Lat} \\
\midrule
Factorial Pooled (140) & 30/140 (21.4\%) & 45/140 (32.1\%) & 49/140 (35.0\%) & 45/140 (32.1\%) & 50/140 (35.7\%) & 58/140 (41.4\%) & 56/140 (40.0\%) \\
\midrule
9B Math: APEX Shortlist (47) & 0/47 (0\%) & 4/47 (9\%) & 4/47 (9\%) & 4/47 (9\%) & 7/47 (15\%) & 8/47 (17\%) & 9/47 (19\%) \\
9B Math: HMMT Feb 2026 (33) & 13/33 (39\%) & 18/33 (55\%) & 16/33 (48\%) & 19/33 (58\%) & 16/33 (48\%) & 20/33 (61\%) & 21/33 (64\%) \\
9B Math: Pass@1 correct (13) & 13/13 (100\%) & 11/13 (85\%) & 10/13 (77\%) & 13/13 (100\%) & 11/13 (85\%) & 12/13 (92\%) & 13/13 (100\%) \\
9B Math: Pass@1 incorrect (67) & 0/67 (0\%) & 11/67 (16\%) & 10/67 (15\%) & 10/67 (15\%) & 12/67 (18\%) & 16/67 (24\%) & 17/67 (25\%) \\
\midrule
9B Code: LCB Medium (20) & 13/20 (65\%) & 12/20 (60\%) & 17/20 (85\%) & 15/20 (75\%) & 17/20 (85\%) & 16/20 (80\%) & 15/20 (75\%) \\
9B Code: LCB Hard (40) & 4/40 (10\%) & 11/40 (28\%) & 12/40 (30\%) & 7/40 (18\%) & 10/40 (25\%) & 14/40 (35\%) & 11/40 (28\%) \\
\midrule
9B Confirm: AIME 2026 (30+2) (32) & 20/32 (62\%) & 25/32 (78\%) & 24/32 (75\%) & -- & -- & 27/32 (84\%) & 26/32 (81\%) \\
9B Confirm: CMIMC 2025 (28) & 13/28 (46\%) & 18/28 (64\%) & 17/28 (61\%) & -- & -- & 21/28 (75\%) & 24/28 (86\%) \\
\midrule
32B Math: APEX Shortlist (47) & 3/47 (6\%) & 6/47 (13\%) & 7/47 (15\%) & -- & -- & 8/47 (17\%) & 6/47 (13\%) \\
32B Math: HMMT Feb 2026 (33) & 15/33 (45\%) & 12/33 (36\%) & 14/33 (42\%) & -- & -- & 17/33 (52\%) & 15/33 (45\%) \\
\bottomrule
\end{tabular}}
\end{table}

\begin{table}[htbp]
\centering
\caption{Bounded diagnostic experiments on the 23 \texttt{ArXivMath} research problems from \cite{lattimer2026ams} alongside the published higher-budget AMS cost curve on \texttt{gpt-6.1-sol} (where ``Solved'' denotes a correct final answer together with a proof accepted by an LLM judge). Local \texttt{claude-haiku-5-5} and \texttt{claude-sonnet-5-5} runs use the verbatim AMS LLM-judge protocol and the local \texttt{ams\_prover} arm (distinct from vLLM \texttt{AMS-Adapter}); the early-stopped 8-problem \texttt{gpt-6.1-sol} slice is graded deterministically against locked gold and paired against published AMS on the exact same 8 problems.}
\label{tab:app_frontier_arxiv}
\resizebox{\textwidth}{!}{%
\begin{tabular}{@{}llrrrr@{}}
\toprule
Model / Regime & Method & $N$ & Right Ans. & Solved & Mean Cost \\
\midrule
\texttt{gpt-6.1-sol} (AMS published) & Lone Run 1 & 23 & 5/23 (21.7\%) & 4/23 (17.4\%) & \$0.70 \\
\texttt{gpt-6.1-sol} (AMS published) & Lone Best-of-$k$ & 23 & 9/23 (39.1\%) & 8/23 (34.8\%) & \$3.87 \\
\texttt{gpt-6.1-sol} (AMS published) & One Team of 4 & 23 & 14/23 (60.9\%) & 13/23 (56.5\%) & \$12.07 \\
\texttt{gpt-6.1-sol} (AMS published) & Full AMS Prover (1,879 turns) & 23 & 18/23 (78.3\%) & 18/23 (78.3\%) & \$33.78 \\
\midrule
\texttt{claude-haiku-5-5} ($\le 10$ calls) & \texttt{Naive} / \texttt{ams\_prover} / \texttt{Ungated-Lat} & 23 & 2 / 2 / 1 & 0 / 0 / 0 & \$0.67--\$1.84 \\
\texttt{claude-sonnet-5-5} ($\le 10$ calls) & \texttt{Naive} ($k=4$) & 23 & 3/23 (13.0\%) & 0/23 (0.0\%) & \$1.48 \\
\texttt{claude-sonnet-5-5} ($\le 10$ calls) & Local \texttt{ams\_prover} & 23 & 6/23 (26.1\%) & 2/23 (8.7\%) & \$2.46 \\
\texttt{claude-sonnet-5-5} ($\le 10$ calls) & \texttt{Ungated-Lateral} & 23 & 2/23 (8.7\%) & 2/23 (8.7\%) & \$1.31 \\
\midrule
\texttt{gpt-6.1-sol} (AMS, same 8-prob.\ slice) & Full AMS Prover (1,613.4 API resp.) & 8 & 7/8 (87.5\%) & 7/8 (87.5\%) & \$24.61 \\
\texttt{gpt-6.1-sol} ($\le 11$ calls, 8-prob.\ slice) & \texttt{CG-Lateral} (2 strong + 1 mod.\ early stops) & 8 & 0/8 (0.0\%) & -- (proof not graded) & \$0.90 \\
\bottomrule
\end{tabular}}
\end{table}

\begin{table}[htbp]
\centering
\caption{Pure early-stop isolation (\texttt{Qwen3.5-9B}, strict 320{,}000-token hard cap, zero overshoots). Each problem shares the exact same Wave-1 trajectory between Early-ON and forced-continuation Early-OFF. Escapes count problems where Early-ON was wrong and Wave~2 recovered; regressions avoided count problems where Early-ON was right and Wave~2 degraded the answer.}
\label{tab:app_trial1_earlystop}
\resizebox{\textwidth}{!}{%
\begin{tabular}{@{}llrrrrrrrr@{}}
\toprule
Variant & Benchmark & Early-ON & Early-OFF & $\Delta$ (pp) & Stops & Esc./Reg. & Tok. Save & Wall Save & Exact $p$ \\
\midrule
\texttt{CG-Direct} & MathArena80 ($N=80$) & 27/80 (33.8\%) & 27/80 (33.8\%) & +0.0 & 14/80 & 0/0 & 7.3\% & 6.9\% & 1.0000 \\
\texttt{CG-Direct} & LiveCodeBench60 ($N=60$) & 26/60 (43.3\%) & 24/60 (40.0\%) & +3.3 & 24/60 & 0/2 & 21.4\% & 18.4\% & 0.5000 \\
\texttt{CG-Direct} & \textbf{Pooled ($N=140$)} & 53/140 (37.9\%) & 51/140 (36.4\%) & +1.4 & 38/140 & 0/2 & 13.8\% & 12.0\% & 0.5000 \\
\midrule
\texttt{CG-Lateral} & MathArena80 ($N=80$) & 25/80 (31.2\%) & 25/80 (31.2\%) & +0.0 & 13/80 & 0/0 & 7.5\% & 7.1\% & 1.0000 \\
\texttt{CG-Lateral} & LiveCodeBench60 ($N=60$) & 25/60 (41.7\%) & 26/60 (43.3\%) & -1.7 & 21/60 & 1/0 & 19.3\% & 16.1\% & 1.0000 \\
\texttt{CG-Lateral} & \textbf{Pooled ($N=140$)} & 50/140 (35.7\%) & 51/140 (36.4\%) & -0.7 & 34/140 & 1/0 & 12.8\% & 10.9\% & 1.0000 \\
\bottomrule
\end{tabular}}
\end{table}

\begin{table}[htbp]
\centering
\caption{Matched equal-token hard-budget comparison (\texttt{Qwen3.5-9B}, 160k and 320k hard caps across MathArena80 and LiveCodeBench60, $1{,}960$ total evaluations; 320k \texttt{CG-Direct} and \texttt{CG-Lateral} reuse the Early-ON outcomes from Table~\ref{tab:app_trial1_earlystop}). Decomposed solver wall-clock time excludes post-hoc grading ($0.0$\,s on math; $5.8$--$14.2$\,s on 160k coding and $10.4$--$19.3$\,s on 320k coding). Pooled ($N=140$) exact McNemar contrasts for \texttt{CG-Direct} under matched caps show no statistically significant accuracy separation from \texttt{Maj@8} (160k: $+2.1$\,pp, 95\% CI $[-4.3, +8.6]$, $p=0.6636$; 320k: $+0.7$\,pp, CI $[-5.0, +7.1]$, $p=1.0000$) or from \texttt{Wave44-Simple} (160k: $+4.3$\,pp, $p=0.2632$, $p_{\mathrm{Holm}}=1.0000$; 320k: $+2.9$\,pp, $p=0.5235$, $p_{\mathrm{Holm}}=1.0000$). Across all $1{,}960$ runs, only one micro-overshoot occurred (\texttt{Wave44-Simple} on \texttt{apex\_18} at 160k: $160{,}525$ tokens, $+0.33\%$).}
\label{tab:app_hard_budget}
\resizebox{\textwidth}{!}{%
\begin{tabular}{@{}llrrrrrr@{}}
\toprule
Cap / Suite & Method & Solved (Acc.) & Tot.\ Tok. & Out.\ Tok. & Solver Wall & LLM API & Py/Pub \\
\midrule
160k / Math80 (80) & \texttt{CG-Direct} & 21/80 (26.2\%) & 149.1k & 108.2k & 548\,s & 1527\,s & 8.9/0.0\,s \\
 & \texttt{CG-Lateral} & 22/80 (27.5\%) & 149.4k & 109.5k & 554\,s & 1601\,s & 5.9/0.0\,s \\
 & \texttt{Maj@8} & 18/80 (22.5\%) & 155.8k & 127.8k & 489\,s & 1824\,s & 0.5/0.0\,s \\
 & \texttt{Adaptive-Cons.} & 22/80 (27.5\%) & 152.6k & 115.8k & 1143\,s & 1660\,s & 1.7/0.0\,s \\
 & \texttt{Wave44-Simple} & 17/80 (21.2\%) & 149.5k & 121.3k & 497\,s & 1778\,s & 1.3/0.0\,s \\
 & \texttt{AMS-Hard} & 19/80 (23.8\%) & 122.5k & 80.8k & 891\,s & 1126\,s & 7.5/0.0\,s \\
 & \texttt{AMS-Wide} & 18/80 (22.5\%) & 143.3k & 106.7k & 794\,s & 1509\,s & 5.6/0.0\,s \\
\midrule
320k / Math80 (80) & \texttt{CG-Direct} & 27/80 (33.8\%) & 234.8k & 149.3k & 808\,s & 2149\,s & 15.3/0.0\,s \\
 & \texttt{CG-Lateral} & 25/80 (31.2\%) & 241.2k & 153.4k & 870\,s & 2234\,s & 14.6/0.0\,s \\
 & \texttt{Maj@8} & 25/80 (31.2\%) & 199.6k & 148.0k & 560\,s & 2109\,s & 1.6/0.0\,s \\
 & \texttt{Adaptive-Cons.} & 22/80 (27.5\%) & 187.0k & 138.4k & 1459\,s & 1973\,s & 2.2/0.0\,s \\
 & \texttt{Wave44-Simple} & 25/80 (31.2\%) & 182.7k & 135.7k & 518\,s & 1973\,s & 0.4/0.0\,s \\
 & \texttt{AMS-Hard} & 21/80 (26.2\%) & 137.2k & 87.2k & 976\,s & 1212\,s & 6.7/0.0\,s \\
 & \texttt{AMS-Wide} & 24/80 (30.0\%) & 201.6k & 132.8k & 1117\,s & 1888\,s & 9.4/0.0\,s \\
\midrule
160k / LCB60 (60) & \texttt{CG-Direct} & 22/60 (36.7\%) & 142.5k & 79.0k & 474\,s & 1106\,s & 6.0/0.3\,s \\
 & \texttt{CG-Lateral} & 21/60 (35.0\%) & 142.6k & 82.5k & 504\,s & 1172\,s & 4.3/0.1\,s \\
 & \texttt{Maj@8} & 22/60 (36.7\%) & 148.5k & 90.8k & 376\,s & 1258\,s & 5.0/0.2\,s \\
 & \texttt{Adaptive-Cons.} & 20/60 (33.3\%) & 140.4k & 82.2k & 770\,s & 1141\,s & 5.5/0.4\,s \\
 & \texttt{Wave44-Simple} & 20/60 (33.3\%) & 130.3k & 80.0k & 422\,s & 1132\,s & 5.9/0.2\,s \\
 & \texttt{AMS-Hard} & 25/60 (41.7\%) & 137.6k & 70.5k & 803\,s & 961\,s & 8.2/0.1\,s \\
 & \texttt{AMS-Wide} & 25/60 (41.7\%) & 150.2k & 81.8k & 644\,s & 1134\,s & 11.6/0.2\,s \\
\midrule
320k / LCB60 (60) & \texttt{CG-Direct} & 26/60 (43.3\%) & 225.5k & 120.3k & 737\,s & 1694\,s & 9.4/0.2\,s \\
 & \texttt{CG-Lateral} & 25/60 (41.7\%) & 231.7k & 125.2k & 781\,s & 1771\,s & 11.0/0.2\,s \\
 & \texttt{Maj@8} & 27/60 (45.0\%) & 217.3k & 124.6k & 532\,s & 1729\,s & 6.0/0.6\,s \\
 & \texttt{Adaptive-Cons.} & 26/60 (43.3\%) & 196.9k & 117.6k & 1275\,s & 1629\,s & 4.7/0.6\,s \\
 & \texttt{Wave44-Simple} & 24/60 (40.0\%) & 173.8k & 105.2k & 518\,s & 1495\,s & 5.5/0.3\,s \\
 & \texttt{AMS-Hard} & 25/60 (41.7\%) & 183.7k & 87.0k & 1030\,s & 1187\,s & 12.3/0.2\,s \\
 & \texttt{AMS-Wide} & 24/60 (40.0\%) & 238.2k & 117.4k & 1072\,s & 1619\,s & 16.3/0.4\,s \\
\bottomrule
\end{tabular}}
\end{table}

\begin{table}[htbp]
\centering
\caption{Exact two-sided paired McNemar contrasts for Trial~2 (Table~\ref{tab:app_hard_budget}, \texttt{Qwen3.5-9B} at 160k and 320k caps). Each cell reports the four pre-specified primary contrasts for \texttt{CG-Direct} (Holm--Bonferroni adjusted within each 4-test family) plus the exploratory contrast against \texttt{Maj@8} (unadjusted). No primary contrast is statistically significant ($p_{\mathrm{Holm}} \ge 0.2812$ across all cells; $p_{\mathrm{Holm}} = 1.0000$ against \texttt{Wave44-Simple} in every cell).}
\label{tab:app_trial2_mcnemar}
\resizebox{\textwidth}{!}{%
\begin{tabular}{@{}llrrrrr@{}}
\toprule
Cap / Scope ($N$) & Contrast (\texttt{CG-Direct} vs.) & Discordant & $\Delta$ (pp) & 95\% CI (pp) & Exact $p$ & $p_{\mathrm{Holm}}$ \\
\midrule
160k / Math80 (80) & \texttt{Adaptive-Cons.} (prim.) & +3/-4 & -1.25 & [-7.5, +5.0] & 1.0000 & 1.0000 \\
 & \texttt{Wave44-Simple} (prim.) & +8/-4 & +5.00 & [-3.8, +13.8] & 0.3877 & 1.0000 \\
 & \texttt{AMS-Hard} (prim.) & +6/-4 & +2.50 & [-5.0, +10.0] & 0.7539 & 1.0000 \\
 & \texttt{AMS-Wide} (prim.) & +9/-6 & +3.75 & [-5.0, +13.8] & 0.6072 & 1.0000 \\
 & \texttt{Maj@8} (expl.) & +7/-4 & +3.75 & [-3.8, +12.5] & 0.5488 & -- \\
\midrule
160k / LCB60 (60) & \texttt{Adaptive-Cons.} (prim.) & +6/-4 & +3.33 & [-6.7, +13.3] & 0.7539 & 1.0000 \\
 & \texttt{Wave44-Simple} (prim.) & +5/-3 & +3.33 & [-5.0, +13.3] & 0.7266 & 1.0000 \\
 & \texttt{AMS-Hard} (prim.) & +3/-6 & -5.00 & [-15.0, +5.0] & 0.5078 & 1.0000 \\
 & \texttt{AMS-Wide} (prim.) & +2/-5 & -5.00 & [-13.3, +3.3] & 0.4531 & 1.0000 \\
 & \texttt{Maj@8} (expl.) & +5/-5 & +0.00 & [-10.0, +10.0] & 1.0000 & -- \\
\midrule
160k / Pooled (140) & \texttt{Adaptive-Cons.} (prim.) & +9/-8 & +0.71 & [-5.0, +6.4] & 1.0000 & 1.0000 \\
 & \texttt{Wave44-Simple} (prim.) & +13/-7 & +4.29 & [-2.1, +10.7] & 0.2632 & 1.0000 \\
 & \texttt{AMS-Hard} (prim.) & +9/-10 & -0.71 & [-6.4, +5.7] & 1.0000 & 1.0000 \\
 & \texttt{AMS-Wide} (prim.) & +11/-11 & +0.00 & [-6.4, +6.4] & 1.0000 & 1.0000 \\
 & \texttt{Maj@8} (expl.) & +12/-9 & +2.14 & [-4.3, +8.6] & 0.6636 & -- \\
\midrule
320k / Math80 (80) & \texttt{Adaptive-Cons.} (prim.) & +10/-5 & +6.25 & [-2.5, +16.2] & 0.3018 & 0.9053 \\
 & \texttt{Wave44-Simple} (prim.) & +7/-5 & +2.50 & [-6.2, +11.2] & 0.7744 & 1.0000 \\
 & \texttt{AMS-Hard} (prim.) & +7/-1 & +7.50 & [+1.2, +15.0] & 0.0703 & 0.2812 \\
 & \texttt{AMS-Wide} (prim.) & +9/-6 & +3.75 & [-5.0, +13.8] & 0.6072 & 1.0000 \\
 & \texttt{Maj@8} (expl.) & +6/-4 & +2.50 & [-5.0, +10.0] & 0.7539 & -- \\
\midrule
320k / LCB60 (60) & \texttt{Adaptive-Cons.} (prim.) & +5/-5 & +0.00 & [-10.0, +10.0] & 1.0000 & 1.0000 \\
 & \texttt{Wave44-Simple} (prim.) & +6/-4 & +3.33 & [-6.7, +13.3] & 0.7539 & 1.0000 \\
 & \texttt{AMS-Hard} (prim.) & +5/-4 & +1.67 & [-8.3, +11.7] & 1.0000 & 1.0000 \\
 & \texttt{AMS-Wide} (prim.) & +4/-2 & +3.33 & [-5.0, +11.7] & 0.6875 & 1.0000 \\
 & \texttt{Maj@8} (expl.) & +4/-5 & -1.67 & [-11.7, +8.3] & 1.0000 & -- \\
\midrule
320k / Pooled (140) & \texttt{Adaptive-Cons.} (prim.) & +15/-10 & +3.57 & [-3.6, +10.7] & 0.4244 & 1.0000 \\
 & \texttt{Wave44-Simple} (prim.) & +13/-9 & +2.86 & [-3.6, +9.3] & 0.5235 & 1.0000 \\
 & \texttt{AMS-Hard} (prim.) & +12/-5 & +5.00 & [-0.7, +10.7] & 0.1435 & 0.5739 \\
 & \texttt{AMS-Wide} (prim.) & +13/-8 & +3.57 & [-2.9, +10.0] & 0.3833 & 1.0000 \\
 & \texttt{Maj@8} (expl.) & +10/-9 & +0.71 & [-5.0, +7.1] & 1.0000 & -- \\
\bottomrule
\end{tabular}}
\end{table}

\begin{table}[htbp]
\centering
\caption{Pre-specified prospective replication on \texttt{ConfirmProspective60} across \texttt{Qwen3.5-9B} (Panel~A, 300 runs) and \texttt{Qwen3-32B-FP8} (Panel~B, 300 runs; 600 runs total, strict 320{,}000-token hard cap, zero overshoots): 30 problems from \nolinkurl{MathArena/brumo_2025} and 30 from \nolinkurl{MathArena/hmmt_nov_2025}. Exact McNemar contrasts versus \texttt{CG-Direct} (primary: \texttt{Adaptive-Cons.}; 3-test Holm secondary family: \texttt{AMS-Hard}, \texttt{Wave44-Simple}, \texttt{CG-Lateral}).}
\label{tab:app_prospective60}
\resizebox{\textwidth}{!}{%
\begin{tabular}{@{}lrrrrrrr@{}}
\toprule
Method & Pooled ($N=60$) & BRUMO (30) & HMMT Nov (30) & Tot.\ Tok. & Solver Wall & LLM API & vs.\ \texttt{CG-Direct} ($p$ / $p_{\mathrm{Holm}}$) \\
\midrule
\multicolumn{8}{@{}l}{\textbf{Panel A: \texttt{Qwen3.5-9B} (300 runs, 320k hard cap, 0 overshoots)}} \\
\midrule
\texttt{CG-Direct} & 47/60 (78.3\%) & 25/30 (83.3\%) & 22/30 (73.3\%) & 188.5k & 599\,s & 1582\,s & -- \\
\texttt{CG-Lateral} & 46/60 (76.7\%) & 25/30 (83.3\%) & 21/30 (70.0\%) & 182.6k & 576\,s & 1511\,s & 1.0000 / 1.0000 \\
\texttt{Adaptive-Cons.} & 46/60 (76.7\%) & 26/30 (86.7\%) & 20/30 (66.7\%) & 150.9k & 1075\,s & 1525\,s & 1.0000 (prim.) \\
\texttt{Wave44-Simple} & 44/60 (73.3\%) & 23/30 (76.7\%) & 21/30 (70.0\%) & 146.3k & 412\,s & 1498\,s & 0.5488 / 1.0000 \\
\texttt{AMS-Hard} & 40/60 (66.7\%) & 24/30 (80.0\%) & 16/30 (53.3\%) & 138.1k & 905\,s & 1106\,s & 0.0391 / 0.1172 \\
\midrule
\multicolumn{8}{@{}l}{\textbf{Panel B: \texttt{Qwen3-32B-FP8} (300 runs, 320k hard cap, 0 overshoots)}} \\
\midrule
\texttt{CG-Direct} & 46/60 (76.7\%) & 25/30 (83.3\%) & 21/30 (70.0\%) & 128.1k & 1367\,s & 3259\,s & -- \\
\texttt{CG-Lateral} & 47/60 (78.3\%) & 26/30 (86.7\%) & 21/30 (70.0\%) & 117.7k & 1245\,s & 3011\,s & 1.0000 / 1.0000 \\
\texttt{Adaptive-Cons.} & 43/60 (71.7\%) & 24/30 (80.0\%) & 19/30 (63.3\%) & 128.5k & 2368\,s & 3267\,s & 0.3750 (prim.) \\
\texttt{Wave44-Simple} & 44/60 (73.3\%) & 26/30 (86.7\%) & 18/30 (60.0\%) & 127.8k & 1152\,s & 3324\,s & 0.7266 / 1.0000 \\
\texttt{AMS-Hard} & 46/60 (76.7\%) & 27/30 (90.0\%) & 19/30 (63.3\%) & 99.7k & 2003\,s & 2397\,s & 1.0000 / 1.0000 \\
\bottomrule
\end{tabular}}
\end{table}

\clearpage
\section{Prompt Specifications and Reproducibility Manifest}
\label{app:prompts}
\begingroup\sloppy
The complete companion repository at \url{https://github.com/mfischetti-arch/cg-lateral} hosts the full \texttt{CG-Lateral-SKILL.md} (v2.6) specification, exact role prompt templates (\nolinkurl{cluster_upscale/lateral_arms.py} and \nolinkurl{ams_vllm_adapter.py}), the pre-specified internal Block~2 protocol (\nolinkurl{docs/PREREGISTRATION_TRIAL123_2026-12-06.md}), the verified raw archives below, and \nolinkurl{paper/build_paper_assets.py}, which deterministically regenerates \texttt{paper\_metrics\_verified.json}, all eleven LaTeX table/macro files under \texttt{paper/tables/}, and all four vector figures under \texttt{paper/figures/}.

\paragraph{Archive, Dataset, and Model Provenance.}
\begin{itemize}[leftmargin=*, itemsep=2pt]
  \item \textbf{Open-research frontier models (Sections~\ref{sec:discovery}--\ref{sec:po_cases}):} Flagship frontier reasoning models from Google Gemini, Anthropic Claude, and OpenAI GPT available to the public as of December~6, 2026, operated at high/maximum reasoning effort with isolated local Python and Lean toolchain \texttt{v4.36.0} execution and fresh-context (\texttt{no fork}) cross-family dual auditing across providers.
  \item \textbf{Open-weight models (Section~\ref{sec:ablations}):} \nolinkurl{Qwen/Qwen3.5-9B} (HuggingFace commit \texttt{c2022362}, \texttt{bfloat16}, \nolinkurl{--max-model-len 65536}, \nolinkurl{--language-model-only}, \nolinkurl{--reasoning-parser qwen3}, \nolinkurl{--tool-call-parser qwen3_coder}); \nolinkurl{Qwen/Qwen3-32B-FP8} (commit \texttt{aa55da1e}, native \texttt{e4m3} FP8, \nolinkurl{--dtype auto}, \nolinkurl{--max-model-len 40960}, \nolinkurl{--reasoning-parser qwen3}, \nolinkurl{--tool-call-parser hermes}).
  \item \textbf{Hardware and serving:} Single-GPU shards on NVIDIA RTX PRO~6000 Blackwell (96\,GB VRAM) via \texttt{vLLM} with \nolinkurl{--enable-prefix-caching} and \nolinkurl{--gpu-memory-utilization 0.90}; isolated Python subprocess sandbox (\nolinkurl{resource.setrlimit}, 15\,s per script, zero network).
  \item \textbf{Verified raw inputs (SHA-256 12-char prefixes; full hashes in repository manifest):} Block~1 archives \nolinkurl{runs/upscale_qwen35_9b_all140.zip} (\ValShaSuiteOne{}) and \nolinkurl{runs/upscale_suite2_all280.zip} (\ValShaSuiteTwo{}); Block~2 matched-cap archives \nolinkurl{runs/upscale_trial123_qwen35_9b_2260.zip} (\ValShaTrialOneTwoThree{}, \ValNHardBudgetNineB{} rows on \texttt{Qwen3.5-9B} across five passes) and \nolinkurl{runs/upscale_trial3b_q32b_prospective60_300.zip} (\ValShaTrialThreeB{}, \ValNHardBudgetThreeTwoB{} prospective rows on \texttt{Qwen3-32B-FP8} at 320k); prospective dataset \nolinkurl{cluster_upscale/confirm_prospective_n60.jsonl} (\ValShaProspectiveDataset{}); \texttt{ArXivMath} diagnostic archives \nolinkurl{runs/claude_haiku55_v21_full23.zip} (\ValShaHaiku{}), \nolinkurl{runs/claude_sonnet55_v21_full23.zip} (\ValShaSonnet{}), \nolinkurl{runs/gpt61_cg_lateral_full23/results.jsonl} (\ValShaGptSlice{}; 8 evaluated IDs: \texttt{sep\_p9}, \texttt{sep\_p12}, \texttt{sep\_p1}, \texttt{sep\_p30}, \texttt{sep\_p25}, \texttt{sep\_p43}, \texttt{sep\_p41}, \texttt{sep\_p48}), and locked reference file \nolinkurl{benchmark/gold_locked.json} (\ValShaGold{}).
  \item \textbf{Protocol configuration:} Block~1 used flags \texttt{--max-calls 12} (a 1-call safety margin above the theoretical maximum $C_{\max}=11$ of Algorithm~\ref{alg:cg_lateral}), \texttt{--max-tokens 320000}, \texttt{--per-call-max-tokens 16384}, and \texttt{--workers 4} (frozen prior to \texttt{Confirm60} in the internal development repository at commit \texttt{6386ae91}, protocol v2.2; single-seed runs with \texttt{seed\_base=20}; nominal pre-call cap check yielded \ValOverCGDir{}/\ValOverCGLat{}/\ValOverAms{}/\ValOverMaj{} overshoots for \texttt{CG-Direct}/\texttt{CG-Lateral}/\texttt{AMS-Adapter}/\texttt{Maj@8}, max \ValMaxTokObserved{}). Block~2 (pre-specified in \nolinkurl{docs/PREREGISTRATION_TRIAL123_2026-12-06.md}, SHA-256 prefix \ValShaPrereg{}, committed in the internal development repository at commits \texttt{2faefbfc} and \texttt{a578228f} on December~6, 2026, prior to December~7--8 execution with \texttt{seed\_base=400}) enforced pre-request token reservation and dynamic \texttt{max\_tokens} clamping at 160k and 320k caps with hardened gate mode and decomposed wall-clock accounting (\texttt{solver\_wall\_s}, \texttt{llm\_api\_s}, \texttt{python\_tool\_s}, \texttt{public\_test\_s}, \texttt{posthoc\_grading\_s}), yielding zero overshoots on all four 320k passes and on 160k coding, and one $+525$-token ($+0.33\%$) micro-overshoot (\texttt{Wave44-Simple} on \texttt{apex\_18} at 160k: 160{,}525 tokens).
\end{itemize}

\paragraph{Summary of Role Prompts and Baselines (full prompt texts in \nolinkurl{cluster_upscale/lateral_arms.py}).}
\begin{itemize}[leftmargin=*, itemsep=2pt]
  \item \textbf{Wave~1 solvers:} \texttt{Direct-1/2} solve directly and verify intermediate steps via \nolinkurl{run_python}. \texttt{Blind-PO} selects a structural metaphor from the fixed 12-word pool (\texttt{hinge}, \texttt{sieve}, \texttt{shadow}, \texttt{prism}, \texttt{pendulum}, \texttt{ledger}, \texttt{loom}, \texttt{compass}, \texttt{ballast}, \texttt{echo}, \texttt{keystone}, \texttt{crucible}) and one of four orthogonal paradigm lenses (invariants/obstructions, generating functions/duality, small-$N$ reverse-engineering, or probabilistic/symmetry reinterpretation) deterministically via \texttt{SHA-256(problem\_id:offset)} (offsets 1, 2 in Wave~1; 7, 9, 13 in Wave~2; 100\% blind to the problem statement). \texttt{Mimic} writes a small-$N$ exhaustive Python script first to uncover boundary traps before generalizing. \texttt{CG-Direct} runs four independent \texttt{Direct} solvers.
  \item \textbf{Gate verifiers:} The \emph{Fresh-Context Counterexample-Only Auditor} receives only $(P, a_1, \text{proof})$ with zero prior history and flags a refutation via a JSON \nolinkurl{refuted_with_counterexample: true} field plus non-empty counterexample text (nominal Block~1 defaults to early stop on missing/unparseable strong-consensus JSON; hardened Block~2 requires parseable JSON and otherwise proceeds to Wave~2). The \emph{Blind Falsifier+Judge} evaluates shuffled anonymous labels (\texttt{Cand-A..D}), records model-reported counterexamples, and assigns soundness scores $S_5 \in [0, 10]$ (0--3 fatal flaw, 4--6 unverified gap, 7--8 sound sketch with minor gaps, 9--10 complete rigorous proof; for moderate coding consensus, nominal Block~1 checks $S_5 \ge 7$ on the judge's top candidate whereas hardened Block~2 checks $S_5(a_1) \ge 7$ on the public-test leader).
  \item \textbf{Wave~2 escape solvers:} \texttt{Tabu-Escape} is instructed at the prompt level to avoid the top 7 non-stopword recurring domain terms extracted from Wave~1 by word frequency; \texttt{Seed-Incubation} invents an abstract mechanism from a fresh \texttt{PO} cue before mapping it onto $P$; \texttt{Anti-Prover} first attempts to falsify $a_1$ via Python counterexamples and, if unrefuted, closes its proof gap independently; \texttt{Crossover-PO} recombines up to two anonymized Wave-1 sketches with an inverted framing.
  \item \textbf{Baselines:} \texttt{AMS-Adapter} / \texttt{AMS-Hard} implements Seed Explorer $\to$ \texttt{CFVS} (\texttt{evs.py} schema) $\to$ two parallel \nolinkurl{evs.VERIFIED} rollouts $\to$ frequency/test-ranked deduplication $\to$ up to two complete and one partial sequential 2-agent Proof Team (Builder + Peer Checker) plus high-effort \texttt{verifier.py} (\texttt{CONTRACT}+\texttt{VERIFY}) cycles within 12 calls. \texttt{AMS-Wide} reallocates the same 12-call cap to six exploratory calls (1 seed + 1 \texttt{CFVS} + 4 rollouts) plus up to two complete 3-call verification cycles. \texttt{Adaptive-Consistency} samples sequentially up to $k_{\max}=8$ using the Dirichlet stopping criterion of~\cite{aggarwal2023adaptive}. \texttt{Wave44-Simple} runs a 4-solver Wave~1 with zero LLM verification, stopping early on strong consensus ($\ge 3/4$ on math; $\ge 2$ passing all public tests on coding) and otherwise running a 4-solver Wave~2 before selecting by pooled majority vote (or top public-test pass count on coding).
\end{itemize}
\endgroup

\clearpage
\section{Standalone Agent Skill Summary (\texttt{CG-Lateral} v2.6)}
\label{app:skill}

{\sloppy For practitioners deploying \texttt{CG-Lateral} inside interactive coding or mathematical discovery agents, the box below summarizes the operational specification of the companion \nolinkurl{CG-Lateral-SKILL.md} file (full 187-line machine-readable specification available at \url{https://github.com/mfischetti-arch/cg-lateral}), aligned with Section~\ref{sec:protocol}. Note that the controlled open-weight ablations of Section~\ref{sec:ablations} evaluated protocol v2.2 (Items~1, 2, 4, and~5 below without the later open-research Stall-Type and Progress/Stall gates added in v2.5--v2.6).\par}

\medskip
\noindent\fbox{%
\begin{minipage}{0.96\textwidth}
\footnotesize
\textbf{Skill Name:} \texttt{cg-lateral} (Consensus-Gated Lateral Prompting, v2.6)\\[4pt]
\textbf{1. Core Principle and Regime Selection.}
Allocate test-time budget across parallel solver waves governed by zero-call gates, never overturning unrefuted mathematical consensus on stylistic grounds. Use \texttt{CG-Direct} ($\pi=\text{off}$) as the default on compact models or routine coding benchmarks; as a hypothesized high-capability regime, keep \texttt{PO} active on frontier models tackling hard mathematical stalls, subject to the Stall-Type and Progress/Stall gates below.\\[4pt]
\textbf{2. Bounded Wave~1 (4 Parallel Solvers) and Consensus Gate.}
Launch 4 independent parallel solvers with local Python verification (\texttt{Direct-1}, \texttt{Direct-2}, \texttt{Blind-PO}, \texttt{Mimic}; or 4 \texttt{Direct} solvers in \texttt{no-prov} mode). Normalize answers (0 calls, breaking ties by slot order) and branch:
\begin{itemize}[leftmargin=14pt, itemsep=1pt, topsep=2pt]
  \item \emph{Strong consensus} ($\ge 3/4$ identical on math, or $\ge 2$ passing all public tests on code): run 1 Fresh-Context Counterexample-Only Auditor (\texttt{no fork}, zero prior chat history); early-stop at 5 role invocations if parseable JSON returns no counterexample (proceeding to Wave~2 on refutation or malformed JSON in hardened mode).
  \item \emph{Moderate consensus} ($2/4$ on math, or $1$ passing all public tests on code): run 1 Combined Blind Falsifier+Judge on shuffled anonymous labels (\texttt{Cand-A..D}); early-stop if the leader is unrefuted, selected (or passes all public tests on code), and scores $S_5 \ge 7$ (on $a_1$'s own score in hardened mode).
  \item \emph{Split / Stall}: skip Judge and Auditor; run 1 diagnostic Falsifier to collect model-reported counterexamples and a concise failure summary, then proceed directly to Wave~2.
\end{itemize}
\textbf{3. \texttt{PO} Generation and Movement (\texttt{Interpret $\to$ Act $\to$ Choose}).}
A \texttt{PO} cue is \emph{not} a literal claim to prove or disprove; it is a deliberate stepping stone to escape a stalled representation. Generate cues without human hints by regime: (a)~on bounded benchmarks, pick a word from the fixed 12-word pool (\texttt{hinge}, \texttt{sieve}, \texttt{shadow}, \texttt{prism}, \texttt{pendulum}, \texttt{ledger}, \texttt{loom}, \texttt{compass}, \texttt{ballast}, \texttt{echo}, \texttt{keystone}, \texttt{crucible}) plus one orthogonal lens via \texttt{SHA-256(problem\_id:offset)}; (b)~on open conjectures, emit either a pure non-mathematical metaphor, a \emph{pheromone} lifted from a numerical anomaly in a failed log (e.g., zero dual weights), or a counter-claim/coordinate-inversion brief diagnosing the stalled axis. To execute movement on a cue: (i)~\emph{Interpret}---write two distinct technical readings that change a concrete decision and pick the bolder one; (ii)~\emph{Act}---run the cheapest Python probe, LP/SAT check, or counterexample search that tests it; (iii)~\emph{Choose}---retain only readings that shift a testable decision or collapse the search space, discarding imagery that merely renames the incumbent.\\[4pt]
\textbf{4. Hard Quarantine, Conditional Method Tabu, and Stall Gating.}
Demote a candidate answer/claim (\emph{Hard Quarantine}) only on a model-reported counterexample (math) or failed executable test (coding). Before applying \emph{Method Tabu}~\cite{glover1989tabu} or \texttt{PO}, apply two zero-call gates:
\begin{itemize}[leftmargin=14pt, itemsep=1pt, topsep=2pt]
  \item \emph{Stall-Type Gate:} distinguish \emph{Formalization/API Friction} (valid proof skeleton failing on Lean tactics/API $\to$ direct interactive repair, zero Method Tabu) from \emph{Conceptual Stall} (missing bridge, counterexample, or two repair cycles with zero error reduction $\to$ activate \texttt{PO}, conceptual Method Tabu, and Anti-Prover).
  \item \emph{Progress/Stall Gate:} in iterative search with an exact scalar evaluator, apply Method Tabu and clean-slate \texttt{PO} escape only when relative progress falls below threshold $\tau$ (default $5\times 10^{-5}$), avoiding blind-divergence overhead while an incumbent paradigm is still improving.
\end{itemize}
\textbf{5. Wave~2 --- Black-Hole Escape (4 Parallel Solvers $\to$ 8 Total Shots) and Arbitration.}
Feed Wave~2 the concise failure diagnosis: (1)~\texttt{Tabu-Escape}, (2)~\texttt{Seed-Incubation}, (3)~\texttt{Anti-Prover}, and (4)~\texttt{Crossover-PO} (or 4 clean-slate retries in \texttt{no-prov} mode). Pool valid candidates, run 1 Blind Shuffled Falsifier+Judge demoting quarantined keys below unrefuted keys (retaining them only as fallback if every key is refuted) and protecting strong cross-wave math consensus ($\ge 3$ votes) above judge overrides, and finish with 1 Fresh-Context Counterexample-Only Auditor (\texttt{no fork}), falling back to the runner-up only if refuted and a runner-up exists.\\[4pt]
\textbf{6. Open-Research Extension (Open-Problem Library Instances, Section~\ref{sec:open_arch}).}
For open conjectures where shallow solvers face false-consensus attractors, disable shallow early stopping and enforce: (i)~a quorum-tagged \texttt{CERTIFIED\_LEDGER.md}; (ii)~mid-flight and final \emph{parallel cross-family dual auditing} (\texttt{no fork}, asymmetric AND-accept / OR-quarantine quorum across two distinct provider families); (iii)~zero-float exact Python verification (\texttt{python -B} and \texttt{python -O} guards); and (iv)~standalone Pure Lean~4 kernel compilation (\texttt{lake build} + \texttt{leanchecker}, zero Mathlib dependencies, zero \texttt{sorry}, core axioms only) when applicable. Full multi-wave scoring rubrics and plateau-escape details are provided in the companion \texttt{CG-Lateral-SKILL.md} file.
\end{minipage}}

\end{document}